\documentclass[11pt]{article}

\usepackage[final]{neurips_2023}
\usepackage{amsmath}
\usepackage{bbm}
\usepackage{graphicx} 
\usepackage{natbib}
\usepackage{algorithm}
\usepackage{algpseudocode}
\usepackage{comment}

\newif\ifshowcomments
\showcommentstrue   

\usepackage[utf8]{inputenc} 
\usepackage[T1]{fontenc}    
\usepackage{hyperref}       
\usepackage{url}            
\usepackage{booktabs}       
\usepackage{amsfonts}       
\usepackage{nicefrac}       
\usepackage{array}
\usepackage{ragged2e}
\usepackage{microtype}      
\usepackage{xcolor}         
\hypersetup{colorlinks=true, allcolors=blue}
\newcolumntype{L}[1]{>{\RaggedRight\arraybackslash}p{#1}}

\newcommand{\papertitle}{Beyond Exchangeability: A Comprehensive Benchmark of Conformal Prediction Under Covariate Shifts}
\title{\papertitle}

\author{%
  \textbf{Yimin Zhao}\textsuperscript{1}\quad
  \textbf{Rui Wang}\textsuperscript{1}\quad
  \textbf{Jiuyao Lu}\textsuperscript{2}\quad
  \textbf{Kevin Z. Lin}\textsuperscript{1}\quad
  \textbf{Michael C. Wu}\textsuperscript{1,3}\\[0.5em]
  \textsuperscript{1} Department of Biostatistics, University of Washington\\
  \textsuperscript{2} Department of Statistics and Data Science, University of Pennsylvania\\
  \textsuperscript{3} Public Health Sciences Division, Fred Hutchinson Cancer Center%
}

\begin{document}

\maketitle

\begin{abstract}
Conformal prediction provides distribution-free uncertainty quantification under exchangeability, but adapting to covariate shift introduces additional assumptions and estimation challenges.
Existing methods are typically evaluated in isolated, favorable regimes and rely on distinct theoretical guarantees, making it difficult for practitioners to identify appropriate strategies without a systematic comparison. Accordingly, we benchmark several methods for conformal prediction under covariate shift against standard split conformal prediction (SCP) as a baseline.  The methods generally fall into four major classes: weight-based methods (WCP and entropy balancing), estimating-equation calibration (DRP), conditional and shift-class guarantee methods (CPCG), and distributionally robust methods (DRO-CP, iso-DRL, and WRCP). 
We compare these methods across four low-dimensional and three high-dimensional simulation settings and one real-world dataset, evaluating target coverage, predictive efficiency, and computational cost using ridge regression predictors and absolute residuals as nonconformity scores. We further examine sensitivity to the choice of propensity score models for density-ratio methods and to radii for distributionally robust methods. In the low-dimensional settings, entropy balancing and WCP under a correctly specified propensity score model achieve near-nominal coverage with finite intervals throughout, whereas propensity score model choice and radius selection substantially affect coverage and interval width. Across the high-dimensional and real-data settings, no method consistently combines near-nominal coverage with informative intervals, highlighting persistent challenges under high dimensionality and poor overlap. We release a unified Python package implementing all evaluated methods, enabling practitioners to apply them to their own data.
\end{abstract}

\section{Introduction}
Conformal prediction \citep{vovk2005algorithmic,lei2018distribution, angelopoulos2021gentle} has emerged as a broadly applicable framework for constructing prediction sets/intervals with finite-sample coverage guarantees. The ability to provide distribution-free prediction sets with finite-sample coverage guarantees under exchangeability has led to its application across domains including genomics \citep{sun2024tissue, zhao2026scope, zhou2026uncertainty, lopez2025conformal}, large language models (LLMs) \citep{gui2024conformal, mohri2402language, band2404linguistic}, drug discovery \citep{luttens2025rapid, orvsolic2023dynamic}, and other high-stakes prediction problems. However, the exchangeability assumption is central to the validity of conformal prediction and, in practice, can often be violated in real-world settings, where models are deployed on populations, environments, or time periods that differ from those used for calibration.  Consequently, a growing body of work has sought to extend conformal prediction beyond the standard exchangeable setting, particularly under covariate shift and its generalizations. Such advances can expand the potential utility of conformal prediction.

The methods considered in this benchmark fall into four broad categories: weight-based methods \citep{tibshirani2019conformal, zhao2017entropy, chan2016globally}; estimating-equation calibration \citep{yang2024doubly}; methods targeting conditional and shift-class coverage guarantees \citep{gibbs2025conformal}; and distributionally robust methods \citep{cauchois2024robust, gui2024distributionally, ai2024not}. Although related, these methods solve distinct calibration problems: weight-based and estimating-equation methods estimate the target score distribution directly, conditional-guarantee methods construct prediction sets valid over a class of shifts, and distributionally robust methods protect against worst-case perturbations. Consequently, their empirical performance hinges on the strength of the covariate shift and how well each method's specific assumptions and tuning choices are met—such as accurately estimated density ratios or conditional score distributions, well-chosen balancing moments in entropy balancing, suitable function classes, or appropriate divergence measures and robustness radii.

Despite this growing methodological literature, systematic evaluation of these methods remains limited. Each method is typically evaluated within its own specialized simulation regime (often one that favors the proposed approach), and its robustness when its assumptions are violated is not well established. It therefore remains difficult to determine which methods are robust in practice, how their coverage and efficiency trade off under realistic shifts, and whether their empirical performance aligns with their theoretical guarantees. Answering these questions is necessary for the appropriate use of conformal prediction under covariate shift.

To address this important gap in the literature, we carry out a systematic benchmark study evaluating conformal prediction methods under covariate shift. Our evaluation compares a broad collection of approaches across both simulated and real-data shift settings. The key evaluation metrics are target-domain coverage, prediction-set efficiency, and robustness across different types and magnitudes of shift.  These represent critical quantities that are of central importance when determining appropriate methods to use.

\section{Problem setup}

\subsection{Standard split conformal prediction}

In this section, we describe the usual split conformal prediction framework. In particular, we assume that we have a labeled source dataset $\mathcal{D}_P = \{(X_i, Y_i)\}_{i=1}^{n_1}$ drawn from a joint distribution $P = P_X \times P_{Y|X}$. We can randomly partition $\mathcal{D}_P$ into two disjoint subsets: a training set $\mathcal{D}_{P}^{\text{train}}$ (with proportion $\kappa$) and a calibration set $\mathcal{D}_{P}^{\text{cal}}$ (with proportion $1-\kappa$, containing $n_{\text{cal}}$ points). The objective is to construct, given a new covariate $X_{\text{test}} \sim P_X$, a prediction set for its unobserved response $Y_{\text{test}}$ with marginal coverage at least $1-\alpha$, where $\alpha \in (0,1)$ is a prespecified miscoverage level.

Conformal prediction then proceeds by first applying a base prediction algorithm $\mathcal{A}$ to the training set $\mathcal{D}_{P}^{\text{train}}$ to fit a predictive model $\hat{\mu} = \mathcal{A}(\mathcal{D}_{P}^{\text{train}})$. Next, a nonconformity score function $s(x, y)$ is chosen to informally measure how atypical a data point $(x, y)$ is relative to the fitted model. A typical choice for regression is the absolute residual $s(x, y) = |y - \hat{\mu}(x)|$. This score is evaluated on the held-out calibration set to obtain a set of calibration scores: $S_i = s(X_i, Y_i)$ for all $(X_i, Y_i) \in \mathcal{D}_{P}^{\text{cal}}$.

If a new test point $(X_{\text{test}}, Y_{\text{test}})$
is exchangeable with the calibration points, then its
nonconformity score
$S_{\text{test}} = s(X_{\text{test}}, Y_{\text{test}})$
is also exchangeable with the calibration scores
$\{S_i\}_{i \in \mathcal{D}_{P}^{\text{cal}}}$.
Thus, for a desired target coverage level $1-\alpha \in (0,1)$, standard split conformal prediction constructs the prediction interval by finding the empirical quantile of the calibration scores:
\begin{equation*}
    \hat{q}_\alpha = \text{Quantile}\left( \frac{\lceil(1-\alpha)(n_{\text{cal}}+1)\rceil}{n_{\text{cal}}}; \{S_i\}_{i \in \mathcal{D}_{P}^{\text{cal}}} \right)
\end{equation*}
The prediction interval for the new covariate $X_{\text{test}}$ is then formed as $\hat{C}_\alpha(X_{\text{test}}) = \{y \in \mathbb{R} : s(X_{\text{test}}, y) \le \hat{q}_\alpha\}$, which provides the marginal coverage guarantee $\mathbb{P}(Y_{\text{test}} \in \hat{C}_\alpha(X_{\text{test}})) \ge 1-\alpha$.

\subsection{Covariate shift}
In practice, the critical assumption of exchangeability often fails due to distributional shifts \citep{koh2021wilds}. In this benchmark, we consider an unlabeled target (test) dataset $\mathcal{D}_Q = \{X_j\}_{j=1}^{n_2}$ drawn from a new target distribution $Q = Q_X \times Q_{Y|X}$.

Specifically, we focus on the covariate shift setting \citep{tibshirani2019conformal, quinonero2008dataset}. Under covariate shift, we assume that the marginal distribution of the covariates changes between the source and target domains ($P_X \neq Q_X$), but the conditional distribution of the outcome given the covariates remains invariant ($P_{Y|X} = Q_{Y|X}$). This shift can be completely characterized by the likelihood ratio (or density ratio) of the covariates:
\begin{equation*}
    w(x) = \frac{\mathrm{d}Q_X(x)}{\mathrm{d}P_X(x)}
\end{equation*}

Because the distributions of the covariates differ, the nonconformity scores from the target distribution are no longer exchangeable with the scores from the calibration distribution. Standard split conformal prediction may significantly under-cover or over-cover depending on the nature of the shift and the underlying distribution.

Given the labeled source dataset $\mathcal{D}_P$ and the unlabeled target dataset $\mathcal{D}_Q$, the goal under covariate shift is to construct a prediction set/interval $\hat{C}_\alpha(X_{\text{test}})$ for a new test point $X_{\text{test}} \sim Q_X$ that achieves valid marginal coverage over the target distribution: 
\begin{equation*} \mathbb{P}_{Q}\left( Y_{\text{test}} \in \hat{C}_\alpha(X_{\text{test}}) \right) \ge 1 - \alpha, 
\end{equation*} where the probability is taken over the randomness of the training and calibration data from $P$, as well as the new test point $(X_{\text{test}}, Y_{\text{test}})$ from the shifted distribution $Q$. To achieve this target coverage guarantee, a growing line of work has developed conformal calibration procedures that reweight, robustify, or otherwise modify the calibration step to account for the loss of exchangeability (Table~\ref{tab:methods_summary}). We review these methods in the next section.

\section{Review of common approaches}

A useful way to organize methods for conformal prediction under covariate shift is through how they calibrate nonconformity-score thresholds to achieve target-domain coverage. For a fixed score function \(S=s(X,Y)\), define
\begin{equation*}
    F_Q(t) = \mathbb{P}_Q\{s(X,Y) \leq t\}, \qquad
    q_Q(\alpha) = \inf\{t : F_Q(t) \geq 1-\alpha\}.
\end{equation*}
If \(P_{Y|X}=Q_{Y|X}\), \(Q_X\ll P_X\), and \(w(x)=\mathrm{d}Q_X(x)/\mathrm{d}P_X(x)\), then
\begin{equation}
    F_Q(t) = \mathbb{E}_{P}\left[w(X)\mathbbm{1}\{s(X,Y)\leq t\}\right].
    \label{eq:target_score_cdf}
\end{equation}
The target quantile \(q_Q(\alpha)\) provides a common population reference for methods that calibrate a scalar score threshold. The methods below estimate this quantile, calibrate covariate-dependent thresholds, or protect against a class of possible target distributions. Their calibration constructions and assumptions determine the resulting coverage guarantees.

\begin{table}[htbp]
\centering
\small
\renewcommand{\arraystretch}{1.2}
\begin{tabular}{L{4cm} L{9cm}}
\toprule
\textbf{Method} & \textbf{Core idea} \\
\midrule
SCP ({\color{blue}{Baseline}}) \citep{angelopoulos2023conformal} & Exploits exchangeability between training/calibration set and test set. \\
WCP  \citep{tibshirani2019conformal} & Uses the density ratio to compute a weighted quantile of the calibration scores, and estimates the density ratio with a classifier when it is unknown. \\
Entropy balancing (EB) \citep{zhao2017entropy, chan2016globally} & Finds sample weights that maximize the entropy of the calibration distribution, subject to exact constraints that match its covariate moments to those of the test set.  \\
DRP  \citep{yang2024doubly} & Exploits the equivalence between covariate shift and missing at random (MAR) to  propose a doubly robust estimator. \\
CPCG  \citep{gibbs2025conformal} & Creates an interpolation between marginal and conditional validity. \\
DRO-CP  \citep{cauchois2024robust} & Assumes the test distribution lies within an $f$-divergence ball around the training/calibration distribution and constructs prediction intervals that guarantee worst-case coverage over this uncertainty set by adjusting the conformal calibration step via robust worst-case reweighting. \\
iso-DRL \citep{gui2024distributionally} & Proposes a shape-constrained approach to DRO-CP by assuming the unknown density ratio between target and training distributions is isotonic with respect to a partial order (such as an imperfectly estimated density ratio), which recalibrates the density ratio within an $f$-divergence ball to reduce the over-conservativeness of standard DRO-CP methods. \\
WRCP \citep{ai2024not} &  Separates distribution shift into covariate shift and conditional shift and then uses density-ratio weighting for the covariate shift and DRO-style robustness only for the conditional shift, improving efficiency over joint DRO-CP. \\ 
\bottomrule
\end{tabular}
\caption{Overview of conformal prediction methods for covariate shift.}
\label{tab:methods_summary}
\end{table}

\paragraph{Weight-based methods.}
Weight-based methods approximate the target score CDF in \eqref{eq:target_score_cdf} by reweighting the nonconformity scores in the source calibration set, so that the weighted calibration distribution mimics the target score distribution. Methods in this class differ in how they construct the weights. Weighted conformal prediction (WCP) \citep{tibshirani2019conformal} constructs them from the density ratio \(w(x)\), replacing the empirical calibration distribution with a test-point-specific weighted distribution. When unknown, \(w\) can be estimated from the pooled source and target covariates using a probabilistic classifier, such as logistic regression \citep{cox1958regression} or random forests \citep{breiman2001random}. For a new covariate value \(x\), WCP forms the augmented weighted distribution
\begin{equation*}
    \widehat{\mathcal{F}}_{\mathrm{WCP}}^{x}
    =
    \sum_{i\in\mathcal{D}_{P}^{\mathrm{cal}}}
    \hat p_i(x)\delta_{S_i}
    +
    \hat p_{\infty}(x)\delta_{\infty},
    \qquad
    \hat p_i(x)
    =
    \frac{\hat w(X_i)}
    {\sum_{k\in\mathcal{D}_{P}^{\mathrm{cal}}}\hat w(X_k)+\hat w(x)},
    \quad
    \hat p_{\infty}(x)
    =
    \frac{\hat w(x)}
    {\sum_{k\in\mathcal{D}_{P}^{\mathrm{cal}}}\hat w(X_k)+\hat w(x)}.
    \label{eq:wcp_augmented_distribution}
\end{equation*}

Equivalently, for any finite threshold \(t\),
\begin{equation*}
    \widehat F_{\mathrm{WCP}}^{x}(t)
    =
    \frac{\sum_{i\in\mathcal{D}_{P}^{\mathrm{cal}}}\hat w(X_i)\mathbbm{1}\{S_i\leq t\}}
    {\sum_{i\in\mathcal{D}_{P}^{\mathrm{cal}}}\hat w(X_i)+\hat w(x)}.
    \label{eq:wcp_finite_cdf}
\end{equation*}
WCP is conceptually simple and directly targets the desired quantile, but its empirical behavior depends strongly on the quality and stability of the density-ratio estimate.

A second weight-based strategy constructs calibration weights directly from covariate moment constraints, avoiding explicit estimation of the density ratio. Entropy balancing (EB) \citep{zhao2017entropy, chan2016globally, imai2014covariate, zubizarreta2015stable}, originally developed for causal inference, chooses nonnegative weights that sum to one and are as close as possible to the uniform distribution while matching selected moments of the target covariate distribution. Given a set of feature maps
$f_1,\ldots,f_K:\mathcal{X}\rightarrow\mathbb{R}$,
the calibration weights solve
\begin{equation*}
    \hat{p}
    =
    \operatorname*{argmax}_{p_i \geq 0}
    -\sum_{i \in \mathcal{D}_{P}^{\mathrm{cal}}}
    p_i \log p_i
\end{equation*}
subject to
\begin{equation*}
\sum_{i=1}^{n_{\mathrm{cal}}} p_i = 1,
    \qquad
   \sum_{i=1}^{n_{\mathrm{cal}}} 
    p_i f_k(X_i)
    =
    \frac{1}{n_2}\sum_{j=1}^{n_2} f_k(X_j),
    \quad k=1,\ldots,K.
\end{equation*}
We adapt this idea to conformal prediction by applying the resulting weights to the empirical distribution of nonconformity scores in the calibration set. Like WCP, this approach uses reweighting to approximate the target score distribution, but constructs the weights through moment restrictions. Its effectiveness therefore depends on whether the chosen moments capture the aspects of covariate shift relevant to the score distribution and whether those moments can be balanced with the available calibration sample.

\paragraph{Estimating-equation calibration.} 
Doubly robust prediction (DRP) \citep{yang2024doubly} treats the unobserved target outcomes as missing data and calibrates the target score quantile through a doubly robust estimating equation. Let \(T=0\) denote a labeled source observation and \(T=1\) an unlabeled target observation. The score \(S\) is missing when \(T=1\). Since \(P_{Y\mid X}=Q_{Y\mid X}\), the score has the same conditional law in both domains, \(\mathbb{P}(S\leq t\mid X,T=0)=\mathbb{P}(S\leq t\mid X,T=1)\), i.e., \(S\perp T\mid X\). Equivalently, \(\mathbb{P}(T=1\mid X,S)=\mathbb{P}(T=1\mid X)\): missingness depends only on the observed covariates, which is the missing-at-random (MAR) condition. Under MAR, the target score distribution \(\mathbb{P}(S\leq t\mid T=1)\) can be recovered either by reweighting source scores with the domain odds \(\pi(x)\), as in WCP, or by averaging the conditional score CDF \(m(t,x)\), which is shared across domains, over the target covariates, where
\begin{equation*}
    \pi(x)
    =\frac{\mathbb{P}(T=1\mid X=x)}{\mathbb{P}(T=0\mid X=x)}
    =\frac{\mathbb{P}(T=1)}{\mathbb{P}(T=0)}w(x),
    \qquad
    m(t,x)=\mathbb{P}\{S\leq t\mid X=x\}.
\end{equation*}
DRP combines the two in augmented inverse-probability-weighted form. The pooled labeled source and unlabeled target observations are randomly partitioned into two subsets indexed by \(\mathcal I_1\) and \(\mathcal I_2\): \(\hat\pi\), \(\hat m\), and the prediction model are fitted on \(\mathcal I_1\), and the threshold is calibrated on \(\mathcal I_2\) as the smallest \(t\) such that
\begin{align*}
    \widehat\Psi_{\mathrm{DR}}(t)
    &=
    \frac{1}{|\mathcal I_2|}\sum_{i\in\mathcal I_2} \Big(\mathbbm{1}\{T_i=0\}\hat\pi(X_i)
    \left[\mathbbm{1}\{S_i\leq t\}-\hat m(t,X_i)\right] \\
    &\qquad\qquad\qquad+
    \mathbbm{1}\{T_i=1\}
    \left[\hat m(t,X_i)-(1-\alpha)\right]\Big)\geq 0.
\end{align*}
This equation has mean zero at the target \((1-\alpha)\)-quantile if either \(\hat\pi\) or \(\hat m\) is correct, so DRP remains consistent when either the density-ratio or the conditional score-CDF model is correctly specified, a different robustness principle from the distributionally robust worst-case guarantees described later in this section.

\paragraph{Conditional and shift-class guarantee methods.}
Conformal prediction with conditional guarantees (CPCG) \citep{gibbs2025conformal} approaches the problem from a different direction. Instead of targeting a single distribution \(Q\), CPCG seeks coverage simultaneously over a class of covariate shifts defined by a prespecified function class \(\mathcal{F}\). Specifically, each nonnegative function \(f\in\mathcal{F}\) with \(0<\mathbb{E}_P[f(X)]<\infty\) defines a covariate shift with density ratio \(w_f(x)=f(x)/\mathbb{E}_P[f(X)]\). The same function class \(\mathcal{F}\) is used to fit a covariate-dependent quantile function through augmented quantile regression. For a new covariate value \(x\) and a candidate test score \(S\), the procedure solves
\begin{equation*}
    \hat g_S
    =
    \operatorname*{argmin}_{g\in\mathcal{F}}
    \left\{
    \frac{1}{n_{\mathrm{cal}}+1}\left[
    \sum_{i\in\mathcal{D}_{P}^{\mathrm{cal}}}
    \ell_\alpha(g(X_i),S_i)
    + \ell_\alpha(g(x),S)
    \right]
    +\lambda R(g)
    \right\},
\end{equation*}
where \(\ell_\alpha\) is the pinball loss targeting the \(1-\alpha\) quantile, \(R(g)\) is a regularization penalty, and \(\lambda\geq 0\) controls the degree of regularization. Substituting \(S = s(x,y)\) yields the prediction interval
\begin{equation*}
    \hat C_\alpha(x)
    =
    \left\{
    y : s(x,y)\leq \hat g_{s(x,y)}(x)
    \right\}.
\end{equation*}
The complexity of \(\mathcal{F}\) determines the nature
of the coverage guarantee. Finite-dimensional linear
classes can yield simultaneous finite-sample validity
over specified shifts, while richer, infinite-dimensional
classes require regularization and allow for explicit
characterization of coverage errors. In this sense,
CPCG provides an interpolation between marginal and
conditional coverage.

\paragraph{Distributionally robust methods.}
Finally, another line of work replaces direct estimation of \(Q\) with worst-case protection over a neighborhood of possible test distributions. Distributionally robust optimization for conformal prediction (DRO-CP) \citep{cauchois2024robust} uses robust validation to construct prediction intervals that remain valid for any distribution \(R\) in an $f$-divergence ball around the calibration distribution:
\begin{equation*}
    \mathcal{U}_{f,\rho}(P)
    =
    \{R : D_f(R\|P)\leq \rho\}.
\end{equation*}
where \(\rho \geq 0\) is the divergence radius. Thus, whenever the target distribution \(Q\) lies in \(\mathcal{U}_{f,\rho}(P)\), coverage valid over this uncertainty set automatically holds under \(Q\). The corresponding threshold can be written as a worst-case score quantile,
\begin{equation*}
    q_{\mathrm{DRO}}
    =
    \inf\left\{t:
    \inf_{R\in\mathcal{U}_{f,\rho}(P)}
    \mathbb{P}_{R}\{S\leq t\}
    \geq 1-\alpha
    \right\}.
\end{equation*}
In practice, this amounts to using an inflated quantile level determined by \(\rho\).

Isotonic distributionally robust learning (iso-DRL) \citep{gui2024distributionally} incorporates shape constraints into distributionally robust risk evaluation. Rather than allowing arbitrary likelihood-ratio perturbations within a divergence ball, iso-DRL assumes that the risk or density-ratio structure is monotone with respect to an estimated ordering. The method estimates an excess miscoverage term \(\hat\Delta_{\mathrm{iso}}(\alpha)\) under this isotonic constraint and then calibrates at the reduced miscoverage level \(\alpha_{\mathrm{iso}}=\alpha-\hat\Delta_{\mathrm{iso}}(\alpha)\). This preserves a robust-risk interpretation while using additional structure to avoid some of the conservativeness of unconstrained DRO.

Weighted robust conformal prediction (WRCP) \citep{ai2024not} further recognizes that not all parts of a distribution shift are equally difficult to identify. It decomposes the shift into an identifiable covariate shift component and a conditional shift component. Operationally, WRCP first uses density-ratio weighting to account for the covariate shift, then applies an $f$-divergence robustification to protect against the remaining conditional shift. This yields a threshold of the form of a weighted quantile evaluated at an inflated level \(\beta^*=g_{f,\rho}^{-1}(1-\alpha)\), which is designed to be less conservative than treating the entire joint distribution shift as adversarial.

\section{Simulations for low-dimensional scenarios}

\subsection{Simulation design}
We adapt the baseline simulation design from \citet{yang2024doubly} and \citet{kang2007demystifying}: Setting~1 follows their construction up to a rescaling, and Settings~2--4 add variants of this baseline to probe nonlinear mean misspecification, heteroskedasticity, and support shift.

We evaluate all methods at nominal coverage $1-\alpha=0.9$ over 500 Monte
Carlo replications. In each replication, the labeled source sample is randomly
divided using a 1:1 split (50\% for training and 50\% for calibration). We fit
a ridge regression of $Y$ on the untransformed covariates, with penalty
parameter 1, and construct
symmetric prediction intervals using the absolute residual score
$s(x,y)=|y-\widehat\mu(x)|$. In all four settings, each replication contains 3,000
source observations and 2,000 target observations, giving 1,500 training and
1,500 calibration observations. 

Settings 1--3 use a common Gaussian covariate-shift mechanism based on
exponential tilting. In each replication, we first draw a pool of
5,000 candidate covariate vectors from $\mathcal{N}(0,I_4)$ and randomly choose
3,000 observations without weighting to form the labeled source sample. The
remaining 2,000 observations form a target candidate pool. We then construct
the target sample by resampling from this held-out pool with probabilities proportional to
\begin{equation*}
    w(x)=\exp(x^\top\gamma),
    \qquad
    \gamma=(-1,0.5,-0.25,-0.1)^\top .
\end{equation*}
Specifically, we repeatedly accept each target-pool
observation with probability $w(X_i)/\max_j w(X_j)$, keep all accepted
indices, and continue until 2,000 target observations are obtained. Setting 4 instead draws
independent source and target covariates from $\operatorname{Unif}([1,20]^5)$
and $\operatorname{Unif}([10,20]^5)$, respectively.

Across all four settings, outcomes are generated as
$Y=\mu(X)+\sigma(X) 
\varepsilon$, where $\varepsilon\sim\mathcal{N}(0,1)$ is independent of $X$.
Table~\ref{tab:low-dimensional-designs} gives the conditional mean and noise
scale. Setting 1 has a correctly specified linear conditional mean and
homoskedastic errors. Setting 2 introduces nonlinear mean misspecification
through $\exp(X_1)$ and $X_3^2$ while retaining homoskedastic errors, and
Setting 3 adds heteroskedasticity driven by $X_1$, the coordinate subject to
the strongest shift. Setting 4 combines a change in covariate support with
heteroskedasticity. In all four settings the components of $X$ are mutually independent; Appendix~\ref{sec:lowdim-correlated-covariates} reports an additional variant
of Setting~3 with equicorrelated Gaussian covariates
($\Sigma_{jj}=1$, $\Sigma_{jk}=0.2$ for $j\neq k$), for which the conclusions
below are unchanged.

\begin{table}[htbp]
\centering
\small
\renewcommand{\arraystretch}{1.15}
\begin{tabular}{L{2.2cm} L{8.2cm} L{2.6cm}}
\toprule
\textbf{Setting} & $\boldsymbol{\mu(x)}$ & $\boldsymbol{\sigma(x)}$ \\
\midrule
1: Linear-Hom
& $21+2.74x_1+1.37x_2+1.37x_3+1.37x_4$
& $1$ \\
2: Nonlinear-Hom
& $21+2.74\exp(x_1)+1.37x_2+1.37x_3^2+1.37x_4$
& $1$ \\
3: Nonlinear-Het
& $21+2.74\exp(x_1)+1.37x_2+1.37x_3^2+1.37x_4$
& $1+3x_1^2$ \\
4: Uniform-Het
& $x_1+x_2+x_3+x_4+x_5$
& $\sqrt{2+x_1^2}$ \\
\bottomrule
\end{tabular}
\caption{Low-dimensional simulation settings. ``Hom'' and
``Het'' denote homoskedastic and heteroskedastic errors, respectively.}
\label{tab:low-dimensional-designs}
\end{table}

We compare SCP, WCP, DRP, CPCG, DRO-CP, iso-DRL, WRCP, and EB. WCP and iso-DRL estimate the
density ratio by logistic regression,
WRCP uses cross-validated $\ell_1$-penalized
logistic regression, and DRP uses its default Super Learner density-ratio
estimator. We use the agnostic reproducing kernel Hilbert space (RKHS) version of CPCG, and EB exactly matches the
first and raw second moments of the target covariates. Additional implementation
details are given in Appendix~\ref{sec:lowdim-method-configurations}.

For the distributionally robust methods, we evaluate DRO-CP,
iso-DRL, and WRCP on the common numerical radius grid
$\rho\in\{0.005,0.01,0.015,0.02,0.025,0.05\}$. DRO-CP uses a $\chi^2$-divergence
ball, whereas iso-DRL and WRCP use KL-divergence balls, matching the primary experimental configurations in their original papers. In
Table~\ref{tab:low-dimensional-results}, we report separately for each method
and setting the grid value whose empirical coverage is closest to the nominal
0.90 level. DRO-CP additionally provides data-adaptive radius-selection
procedures that learn a direction associated with large calibration scores
using either OLS regression or an SVM classifier and then invert the robust
quantile map to estimate $\widehat\rho$. The main table reports the OLS-based
results. Table~\ref{tab:lowdim-adaptive-drocp} in the Appendix reports the
SVM-based results.

\subsection{Simulation results}
Table~\ref{tab:low-dimensional-results} reports coverage, average
finite interval width, and the percentage of infinite target intervals, defined as predictions returning the entire real line $(-\infty, \infty)$.
Coverage is averaged over 500 Monte Carlo replications. Interval width is averaged over
all finite target intervals; infinite intervals are excluded from the width
calculation and reported separately.

\begin{table}[htbp]
\centering
\scriptsize
\renewcommand{\arraystretch}{1.05}
\resizebox{\textwidth}{!}{%
\begin{tabular}{l r @{\hspace{18pt}} rr @{\hspace{18pt}} c @{\hspace{18pt}} r @{\hspace{18pt}} rrrr}
\toprule
 & \multicolumn{9}{c}{\textbf{Panel A: coverage}} \\
\cmidrule(lr){2-10}
 & \multicolumn{1}{c}{\emph{Baseline}}
 & \multicolumn{2}{c}{\emph{Weight-based}}
 & \multicolumn{1}{c}{\emph{Estimating-equation}}
 & \multicolumn{1}{c}{\emph{Conditional}}
 & \multicolumn{4}{c}{\emph{Distributionally robust}} \\
\cmidrule(lr){2-2}\cmidrule(lr){3-4}\cmidrule(lr){5-5}\cmidrule(lr){6-6}\cmidrule(lr){7-10}
\textbf{Setting} & \textbf{SCP} & \textbf{WCP} & \textbf{EB} & \multicolumn{1}{c}{\textbf{DRP}} & \textbf{CPCG} & \textbf{DRO-CP-OLS} & \textbf{DRO-CP} & \textbf{iso-DRL} & \textbf{WRCP} \\
\midrule
1: Linear-Hom    & 0.900 & 0.901 & 0.898 & 0.874 & 0.987 & 0.937 & 0.926 & 0.903 & 0.928 \\
2: Nonlinear-Hom & 0.793 & 0.904 & 0.898 & 0.839 & 0.846 & 0.929 & 0.885 & 0.860 & 0.930 \\
3: Nonlinear-Het & 0.790 & 0.904 & 0.901 & 0.839 & 0.812 & 0.883 & 0.896 & 0.850 & 0.928 \\
4: Uniform-Het   & 0.817 & 0.916 & 0.895 & 0.874 & 0.834 & 0.946 & 0.898 & 0.855 & 0.937 \\
\midrule
 & \multicolumn{9}{c}{\textbf{Panel B: average finite width}} \\
\cmidrule(lr){2-10}
 & \multicolumn{1}{c}{\emph{Baseline}}
 & \multicolumn{2}{c}{\emph{Weight-based}}
 & \multicolumn{1}{c}{\emph{Estimating-equation}}
 & \multicolumn{1}{c}{\emph{Conditional}}
 & \multicolumn{4}{c}{\emph{Distributionally robust}} \\
\cmidrule(lr){2-2}\cmidrule(lr){3-4}\cmidrule(lr){5-5}\cmidrule(lr){6-6}\cmidrule(lr){7-10}
\textbf{Setting} & \textbf{SCP} & \textbf{WCP} & \textbf{EB} & \multicolumn{1}{c}{\textbf{DRP}} & \textbf{CPCG} & \textbf{DRO-CP-OLS} & \textbf{DRO-CP} & \textbf{iso-DRL} & \textbf{WRCP} \\
\midrule
1: Linear-Hom    & 3.30 & 3.31 & 3.29 & 3.16 & 4.99 & 3.75 & 3.58 & 3.33 & 3.62 \\
2: Nonlinear-Hom & 9.64 & 14.19 & 13.98 & 12.15 & 11.29 & 16.86 & 13.21 & 12.04 & 15.85 \\
3: Nonlinear-Het & 17.77 & 32.34 & 32.05 & 25.44 & 19.45 & 28.79 & 30.44 & 23.64 & 38.25 \\
4: Uniform-Het   & 40.18 & 54.36 & 50.61 & 47.22 & 41.91 & 60.51 & 50.20 & 44.32 & 59.76 \\
\midrule
 & \multicolumn{9}{c}{\textbf{Panel C: infinite intervals (\%)}} \\
\cmidrule(lr){2-10}
 & \multicolumn{1}{c}{\emph{Baseline}}
 & \multicolumn{2}{c}{\emph{Weight-based}}
 & \multicolumn{1}{c}{\emph{Estimating-equation}}
 & \multicolumn{1}{c}{\emph{Conditional}}
 & \multicolumn{4}{c}{\emph{Distributionally robust}} \\
\cmidrule(lr){2-2}\cmidrule(lr){3-4}\cmidrule(lr){5-5}\cmidrule(lr){6-6}\cmidrule(lr){7-10}
\textbf{Setting} & \textbf{SCP} & \textbf{WCP} & \textbf{EB} & \multicolumn{1}{c}{\textbf{DRP}} & \textbf{CPCG} & \textbf{DRO-CP-OLS} & \textbf{DRO-CP} & \textbf{iso-DRL} & \textbf{WRCP} \\
\midrule
1: Linear-Hom    & 0.00 & 0.00 & 0.00 & 0.00 & 0.00 & 0.00 & 0.00 & 0.00 & 0.05 \\
2: Nonlinear-Hom & 0.00 & 0.00 & 0.00 & 0.00 & 0.00 & 0.00 & 0.00 & 0.00 & 0.05 \\
3: Nonlinear-Het & 0.00 & 0.00 & 0.00 & 0.00 & 0.00 & 0.00 & 0.00 & 0.00 & 0.05 \\
4: Uniform-Het   & 0.00 & 0.00 & 0.00 & 0.00 & 0.00 & 0.00 & 0.00 & 0.00 & 1.68 \\
\bottomrule
\end{tabular}%
}
\caption{Low-dimensional simulation results. Coverage is averaged over 500 replications. Width is averaged over finite target intervals only. CPCG results are summarized over replications with
successful RKHS optimization; the numerical-failure rates are 0\% in
Settings~1 and 4, 1.2\% in Setting~2, and 0.4\% in Setting~3.}
\label{tab:low-dimensional-results}
\end{table}

In Setting~1, where the outcome model is correctly specified,
all methods except DRP attain at least the nominal 0.90 coverage level; DRP is
slightly below nominal, with coverage 0.874, but remains close. This behavior is
expected: although the covariate distribution differs between the source and
target populations, the ridge regression model accurately learns the conditional mean, so
the nonconformity scores $|Y-\widehat{\mu}(X)|$ are driven primarily by the
homoskedastic error $|\varepsilon|$ and remain approximately exchangeable across
the two populations. Figure~\ref{fig:correct_conditional_model} shows how
closely the estimated ridge coefficients match their true values.

In Settings~2--4, which introduce outcome-model misspecification, heteroskedasticity, and support shift, CPCG consistently improves coverage over unweighted SCP at the cost of moderately wider intervals (Table~\ref{tab:low-dimensional-results}). Thus, with the chosen radial basis function (RBF) kernel and regularization parameters, CPCG partially mitigates the under-coverage of standard calibration under model misspecification and support shift, though its empirical coverage still falls short of the nominal 0.90 level.

WCP and DRP both rely on estimated density ratios but employ different calibration principles and exhibit distinct empirical behavior (Table~\ref{tab:low-dimensional-results}). WCP maintains near-nominal coverage across all four settings, whereas DRP consistently under-covers. This divergence is closely tied to how the simulation designs align with each method's nuisance estimators. In Settings~1--3, the target sample is generated via log-linear exponential tilting, so WCP's logistic propensity score model is correctly specified and captures the true density ratio with low estimation variance. By contrast, DRP relies on its default Super Learner density-ratio estimator \citep{polley2010super} alongside an estimated conditional score distribution. These findings motivate a sensitivity analysis varying the propensity-score specification to isolate how performance depends on nuisance estimation.

The distributionally robust methods exhibit distinct coverage--efficiency
tradeoffs. The data-adaptive DRO-CP-OLS procedure is conservative in
Settings~1, 2, and 4, but falls below nominal in Setting~3 despite producing
relatively wide intervals. For DRO-CP, iso-DRL, and WRCP, the table reports
only the radius whose empirical coverage is closest to the nominal 0.90
level within the evaluated grid. At these selected radii, DRO-CP is closest
to nominal among the three methods in Settings~2--4, whereas iso-DRL
under-covers and WRCP remains conservative, with relatively wide finite
intervals and 1.68\% infinite intervals in Setting~4. However, coverage
varies appreciably across the candidate radii even within a single setting:
for example, in Setting~3, increasing $\rho$ across the evaluated grid brings
DRO-CP closer to nominal and partially reduces iso-DRL's under-coverage,
but makes WRCP increasingly conservative, with wider intervals accompanying
the coverage gains. These within-setting differences motivate a sensitivity
analysis of coverage and interval efficiency across radius choices, beyond
the single selected result reported in the table.

Entropy balancing attains approximately nominal coverage across all four settings, with only mild under-coverage in Setting~4 (Table~\ref{tab:low-dimensional-results}). Among methods with comparable coverage, its intervals are the narrowest in Settings~1 and~2 and remain narrower than those of WCP in Settings~3 and~4. Entropy balancing therefore provides near-nominal coverage without estimating a density ratio, even though Settings~1--3 are generated by a logistic tilt under which WCP's propensity model is correctly specified.

\subsection{Sensitivity analysis}

Several of the methods considered require practitioners to make specific choices by way of tuning parameters or modeling decisions, with little guidance as to how to select appropriate values or options. The previous results represent the most optimistic outcomes.  Therefore, we now evaluate sensitivity to some critical user specified options.

\subsubsection{Choice of propensity score model}

To evaluate the sensitivity to the choice of propensity score model, we repeated the
Setting~3 (Nonlinear-Het) experiment under two propensity-score specifications. The
correctly specified analysis uses logistic regression, matching the data-generating process. The comparison analysis, labeled
incorrectly specified below, uses non-logistic propensity-score
specifications: the default Super Learner for DRP and random forests for WCP,
iso-DRL, and WRCP. We use the same method-specific radius for both propensity-score analyses in iso-DRL and WRCP, matching the radius selected for the Setting~3 in Table~\ref{tab:low-dimensional-results}: $\rho = 0.05$ for iso-DRL and $\rho = 0.005$ for WRCP.

\begin{table}[htbp]
\centering
\small
\renewcommand{\arraystretch}{1.1}
\begin{tabular}{llrrr}
\toprule
\textbf{Propensity-score analysis} & \textbf{Method} & \textbf{Coverage} & \textbf{Finite width} & \textbf{Infinite intervals (\%)} \\
\midrule
Correctly specified & WCP & 0.904 & 32.34 & 0.00 \\
Correctly specified & DRP & 0.853 & 27.92 & 0.00 \\
Correctly specified & iso-DRL & 0.850 & 23.64 & 0.00 \\
Correctly specified & WRCP & 0.931 & 39.03 & 0.06 \\
\midrule
Incorrectly specified & WCP & 0.869 & 25.08 & 0.00 \\
Incorrectly specified & DRP & 0.839 & 25.44 & 0.00 \\
Incorrectly specified & iso-DRL & 0.838 & 22.20 & 0.00 \\
Incorrectly specified & WRCP & 0.917 & 29.98 & 2.96 \\
\bottomrule
\end{tabular}
\caption{Sensitivity to the choice of propensity score model
in Setting~3. Coverage is averaged over 500 replications.
Width is averaged over finite target intervals only.
Infinite intervals are reported separately. For WRCP, the results under the correctly specified model
differ from those in Table~\ref{tab:low-dimensional-results}
because we use $\ell_2$-penalized logistic regression here
in place of the default cross-validated $\ell_1$-penalized
logistic regression.}
\label{tab:propensity-choice}
\end{table}

As shown in Table \ref{tab:propensity-choice}, the correctly specified logistic propensity score model improves coverage for all propensity-score-dependent methods, with the largest gain for WCP. The
improvement comes with wider intervals for all four methods, especially WCP
and WRCP.

\subsubsection{Choice of radius for distributionally robust methods}

We next varied the radius for the distributionally robust methods, including DRO-CP, iso-DRL, and WRCP in the
Nonlinear-Het setting. DRO-CP does not require a propensity score model. For iso-DRL and WRCP, we use the correctly specified logistic propensity score model. All results are summarized in Table \ref{tab:radius-choice-main}.

\begin{table}[htbp]
\centering
\small
\renewcommand{\arraystretch}{1.1}
\begin{tabular}{llrrr}
\toprule
\textbf{Method} & \textbf{Radius} & \textbf{Coverage} & \textbf{Finite width} & \textbf{Infinite intervals (\%)} \\
\midrule
DRO-CP & 0.005 & 0.831 & 21.35 & 0.00 \\
DRO-CP & 0.01  & 0.845 & 22.98 & 0.00 \\
DRO-CP & 0.015 & 0.856 & 24.29 & 0.00 \\
DRO-CP & 0.02  & 0.865 & 25.46 & 0.00 \\
DRO-CP & 0.025 & 0.871 & 26.38 & 0.00 \\
DRO-CP & 0.05  & 0.896 & 30.44 & 0.00 \\
\midrule
iso-DRL & 0.005 & 0.806 & 19.06 & 0.00 \\
iso-DRL & 0.01  & 0.813 & 19.70 & 0.00 \\
iso-DRL & 0.015 & 0.819 & 20.23 & 0.00 \\
iso-DRL & 0.02  & 0.825 & 20.78 & 0.00 \\
iso-DRL & 0.025 & 0.829 & 21.27 & 0.00 \\
iso-DRL & 0.05  & 0.850 & 23.64 & 0.00 \\
\midrule
WRCP & 0.005 & 0.931 & 39.03 & 0.06 \\
WRCP & 0.01  & 0.940 & 42.39 & 0.06 \\
WRCP & 0.015 & 0.947 & 45.31 & 0.08 \\
WRCP & 0.02  & 0.953 & 48.04 & 0.09 \\
WRCP & 0.025 & 0.957 & 50.52 & 0.12 \\
WRCP & 0.05  & 0.972 & 60.56 & 0.35 \\
\bottomrule
\end{tabular}
\caption{Sensitivity to the choice of robustness radius in Setting 3. Coverage is averaged over 500 replications. Finite
width is averaged over finite target intervals only, and infinite intervals are
reported separately.}
\label{tab:radius-choice-main}
\end{table}

Increasing the radius monotonically increases both coverage and interval width
for all three robust methods. WRCP reaches nominal coverage even at the
smallest radius, whereas DRO-CP approaches nominal only at the largest radius
and iso-DRL remains below nominal throughout this grid.

\subsection{Computational cost}
\begin{figure}[htbp]
    \centering
    \includegraphics[width=\textwidth]{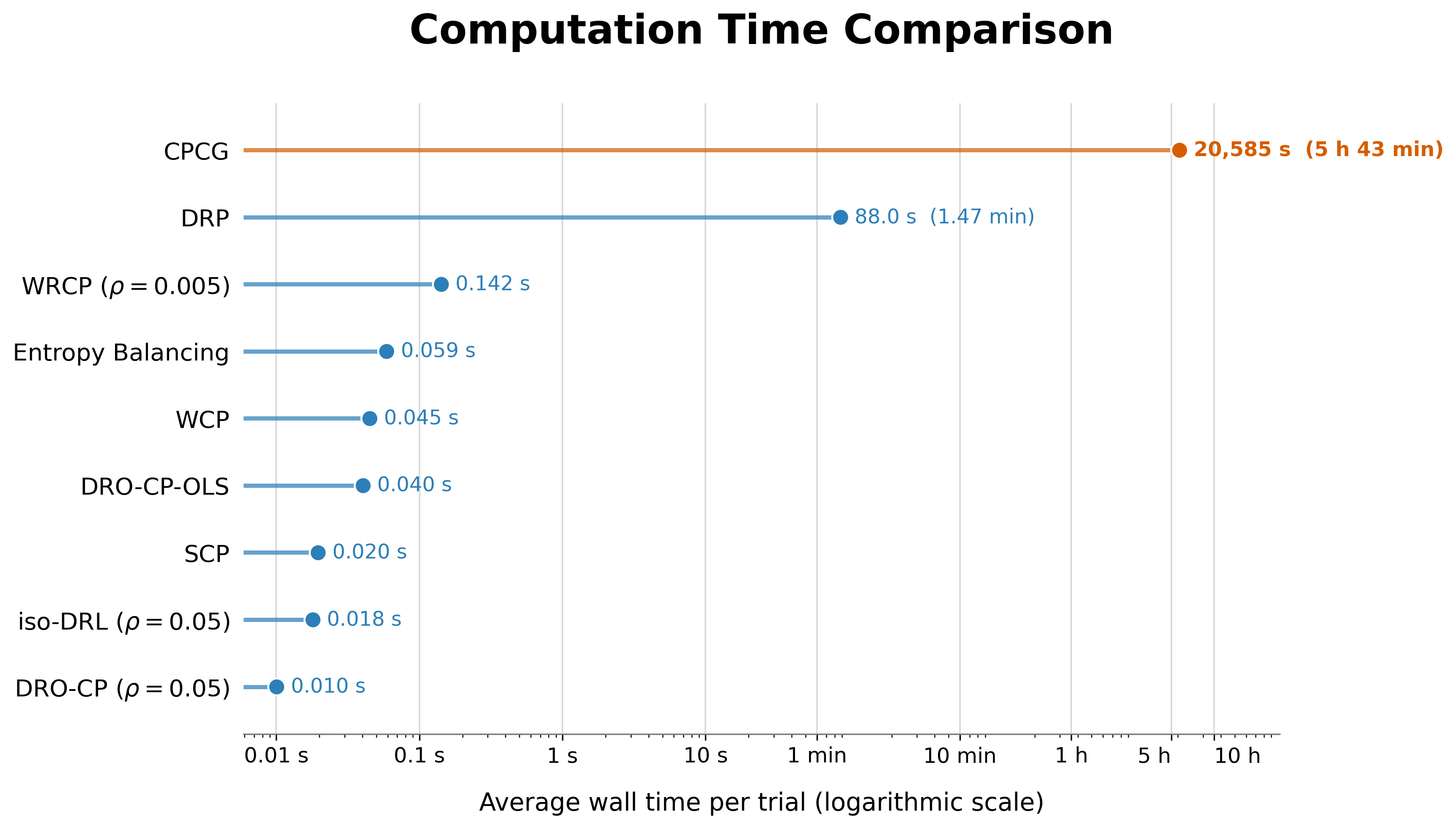}
    \caption{Average time per trial for Setting 3, computed as the total runtime of 10 replications run in parallel
    across four CPU cores divided by 10. The horizontal axis is on a
    logarithmic scale.}
    \label{fig:computation-time-comparison}
\end{figure}

Computational costs represent a secondary, but important, practical consideration for many investigators.  Therefore, we evaluated the runtime of each method across the same 10 simulations under the Nonlinear-Het setting. Each job was allocated four CPU cores and 120~GB of memory; the four cores were used by four parallel worker processes, each processing a subset of the replications. Figure~\ref{fig:computation-time-comparison} reports the average runtime per trial on a logarithmic scale to accommodate the substantial differences across methods. CPCG was by far the most computationally intensive method, requiring several orders of magnitude more runtime than the other approaches. DRP was the second slowest, whereas all remaining methods completed rapidly in sub-second runtimes per trial.

\section{Simulations for high-dimensional scenarios}
Many applications that motivate conformal inference under shift, such as genomics and language-model prediction, involve high-dimensional covariates, whose dimension is comparable to or larger than the sample size. In this scenario, critical quantities the methods rest upon become harder to obtain: density ratios estimated from pooled covariates can become extreme \citep{stojanov2019low}, and the number of moment constraints for balancing can exceed the number of calibration weights. Therefore, in this section, we evaluate a high-dimensional regime in which the number of covariates
exceeds the training and calibration sample sizes.

\subsection{Simulation design}

As in the low-dimensional settings, prediction intervals are constructed at nominal coverage $1-\alpha=0.9$ over 500 Monte Carlo replications using ridge regression ($\text{penalty}=1$ on untransformed covariates) and the absolute-residual score $s(x,y)=|y-\widehat\mu(x)|$. In each replication, we draw 600 covariate vectors independently from
$\mathcal{N}(0,I_p)$ with $p=400$. We select 400 rows uniformly without replacement as
the labeled source sample and use the remaining 200 rows as a finite target
candidate pool. The source sample is split equally into
$n_{\mathrm{train}}=200$ training observations and $n_{\mathrm{cal}}=200$
calibration observations. 

We use the same finite-pool weighted-resampling mechanism as in the
low-dimensional Gaussian settings, but construct a sparse high-dimensional
shift vector as
\begin{equation*}
    \eta_j=
    \begin{cases}
        r_\eta/\sqrt{s_\eta}, & j\leq s_\eta,\\
        0, & j>s_\eta,
    \end{cases}
    \qquad s_\eta=50,
\end{equation*}
and weight target-pool rows by $w_i=\exp(X_i^\top\eta)$. Thus, the shift is
supported on the first 50 coordinates and has magnitude
$\lVert\eta\rVert=r_\eta$.

All settings use the dense coefficient vector $\beta_j=1/\sqrt{p}$ and
independent errors $\varepsilon\sim\mathcal{N}(0,1)$. Table~\ref{tab:highdim-settings}
summarizes the three outcome models. HD1 is correctly specified by the fitted
linear model. HD2 replaces the first $p/4=100$ linear terms, including all 50
shifted coordinates, by coordinatewise exponential terms. HD3 instead
concentrates one exponential term along the normalized shift direction
$\bar\eta=\eta/\lVert\eta\rVert$. We use $r_\eta=1.5$ in HD1 and
$r_\eta=2$ in HD2 and HD3.

\begin{table}[htbp]
\centering
\small
\renewcommand{\arraystretch}{1.15}
\begin{tabular}{L{1.4cm} L{9.7cm} L{2.4cm}}
\toprule
\textbf{Setting} & \textbf{Outcome model} & \textbf{Target shift} \\
\midrule
HD1
& $Y=X^\top\beta+\varepsilon$, $\beta_j=1/\sqrt{p}$
& $r_\eta=1.5$ \\
HD2
& $Y=\sum_{j\leq p/4}\beta_j\exp(X_j)+
   \sum_{j>p/4}\beta_jX_j+\varepsilon$, $\beta_j=1/\sqrt{p}$
& $r_\eta=2$ \\
HD3
& $Y=X^\top\beta+\exp(X^\top\bar\eta)+\varepsilon$,
  $\bar\eta=\eta/\lVert\eta\rVert$, $\beta_j=1/\sqrt{p}$
& $r_\eta=2$ \\
\bottomrule
\end{tabular}
\caption{High-dimensional simulation settings. In every
setting, $p=400$, $s_\eta=50$, and
$n_{\mathrm{train}}=n_{\mathrm{cal}}=n_2=200$.}
\label{tab:highdim-settings}
\end{table}

We compare the same eight methods using the method configurations and common robust-radius grid
from the low-dimensional analysis. We also use the same reporting convention:
the main table shows the fixed-grid radius whose empirical coverage is closest
to 0.90 and reports the data-adaptive OLS-based DRO-CP choice separately.
Complete radius-by-radius results, including the SVM-based DRO-CP choice,
appear in Table~\ref{tab:highdim-full-results}.

The only method-specific modification concerns EB. With $p=400$ and
$n_{\mathrm{cal}}=200$, exact balance of both the first and raw second moments is generally infeasible. We therefore relax these
two vector-valued moment constraints. Let $f_1(x)=x$ and
$f_2(x)=x\odot x$, where $\odot$ denotes elementwise multiplication, and let
$\delta_{\mathrm{EB}}\geq 0$ denote a scalar balance tolerance applied coordinatewise. For
each Monte Carlo replication, EB solves
\begin{equation}
\begin{aligned}
\widehat p(\delta_{\mathrm{EB}})
={}&\operatorname*{argmax}_{p_i\geq 0}
    -\sum_{i=1}^{n_{\mathrm{cal}}}p_i\log p_i \\
\text{subject to }{}&\sum_{i=1}^{n_{\mathrm{cal}}}p_i=1,\\
&\left\|\sum_{i=1}^{n_{\mathrm{cal}}}p_i f_\ell(X_i)
-\frac{1}{n_2}\sum_{j=1}^{n_2}f_\ell(X_j)
\right\|_\infty\leq\delta_{\mathrm{EB}},
\quad \ell=1,2.
\end{aligned}
\label{eq:highdim-eb-tolerance}
\end{equation}
We evaluate a prespecified, setting-specific grid of tolerances \citep{wang2020minimal} and, separately
in each replication, use the smallest value yielding a valid solution. This
selection uses only calibration and target covariates, not outcomes. The grids
are reported in Appendix~\ref{sec:highdim-eb-tolerance-grids}.

\subsection{Simulation results}

Table~\ref{tab:highdim-results} reports mean target coverage, average width
over finite target intervals, and the percentage of infinite target intervals.
Every entry is based on 500 completed replications. 

\begin{table}[htbp]
\centering
\scriptsize
\renewcommand{\arraystretch}{1.05}
\resizebox{\textwidth}{!}{%
\begin{tabular}{l r @{\hspace{18pt}} rr @{\hspace{18pt}} c @{\hspace{18pt}} r @{\hspace{18pt}} rrrr}
\toprule
 & \multicolumn{9}{c}{\textbf{Panel A: coverage}} \\
\cmidrule(lr){2-10}
 & \multicolumn{1}{c}{\emph{Baseline}}
 & \multicolumn{2}{c}{\emph{Weight-based}}
 & \multicolumn{1}{c}{\emph{Estimating-equation}}
 & \multicolumn{1}{c}{\emph{Conditional}}
 & \multicolumn{4}{c}{\emph{Distributionally robust}} \\
\cmidrule(lr){2-2}\cmidrule(lr){3-4}\cmidrule(lr){5-5}\cmidrule(lr){6-6}\cmidrule(lr){7-10}
\textbf{Setting} & \textbf{SCP} & \textbf{WCP} & \textbf{EB} & \multicolumn{1}{c}{\textbf{DRP}} & \textbf{CPCG} & \textbf{DRO-CP-OLS} & \textbf{DRO-CP} & \textbf{iso-DRL} & \textbf{WRCP} \\
\midrule
HD1 & 0.901 & 1.000 & 0.896 & 0.552 & 0.954 & 0.957 & 0.924 & 0.901 & 1.000 \\
HD2 & 0.870 & 1.000 & 0.865 & 0.539 & 0.924 & 0.939 & 0.898 & 0.885 & 1.000 \\
HD3 & 0.505 & 1.000 & 0.497 & 0.370 & 0.547 & 0.611 & 0.602 & 0.532 & 1.000 \\
\midrule
 & \multicolumn{9}{c}{\textbf{Panel B: average finite width}} \\
\cmidrule(lr){2-10}
 & \multicolumn{1}{c}{\emph{Baseline}}
 & \multicolumn{2}{c}{\emph{Weight-based}}
 & \multicolumn{1}{c}{\emph{Estimating-equation}}
 & \multicolumn{1}{c}{\emph{Conditional}}
 & \multicolumn{4}{c}{\emph{Distributionally robust}} \\
\cmidrule(lr){2-2}\cmidrule(lr){3-4}\cmidrule(lr){5-5}\cmidrule(lr){6-6}\cmidrule(lr){7-10}
\textbf{Setting} & \textbf{SCP} & \textbf{WCP} & \textbf{EB} & \multicolumn{1}{c}{\textbf{DRP}} & \textbf{CPCG} & \textbf{DRO-CP-OLS} & \textbf{DRO-CP} & \textbf{iso-DRL} & \textbf{WRCP} \\
\midrule
HD1 & 5.25 & -- & 5.20 & 2.89 & 6.35 & 6.64 & 5.66 & 5.29 & 7.76 \\
HD2 & 6.34 & -- & 6.32 & 3.54 & 7.45 & 8.10 & 6.86 & 6.66 & 9.63 \\
HD3 & 8.47 & -- & 8.33 & 5.76 & 9.57 & 11.62 & 11.22 & 9.21 & 20.39 \\
\midrule
 & \multicolumn{9}{c}{\textbf{Panel C: infinite intervals (\%)}} \\
\cmidrule(lr){2-10}
 & \multicolumn{1}{c}{\emph{Baseline}}
 & \multicolumn{2}{c}{\emph{Weight-based}}
 & \multicolumn{1}{c}{\emph{Estimating-equation}}
 & \multicolumn{1}{c}{\emph{Conditional}}
 & \multicolumn{4}{c}{\emph{Distributionally robust}} \\
\cmidrule(lr){2-2}\cmidrule(lr){3-4}\cmidrule(lr){5-5}\cmidrule(lr){6-6}\cmidrule(lr){7-10}
\textbf{Setting} & \textbf{SCP} & \textbf{WCP} & \textbf{EB} & \multicolumn{1}{c}{\textbf{DRP}} & \textbf{CPCG} & \textbf{DRO-CP-OLS} & \textbf{DRO-CP} & \textbf{iso-DRL} & \textbf{WRCP} \\
\midrule
HD1 & 0.00 & 100.00 & 0.00 & 0.00 & 0.00 & 0.00 & 0.00 & 0.00 & 98.87 \\
HD2 & 0.00 & 100.00 & 0.00 & 0.00 & 0.00 & 0.00 & 0.00 & 0.00 & 99.28 \\
HD3 & 0.00 & 100.00 & 0.00 & 0.00 & 0.00 & 0.00 & 0.00 & 0.00 & 99.28 \\
\bottomrule
\end{tabular}%
}
\caption{High-dimensional simulation results. DRO-CP-OLS
uses the OLS-based data-adaptive radius; the fixed-grid DRO-CP, iso-DRL, and
WRCP columns use the radius with empirical coverage closest to 0.90. EB uses
the smallest feasible balance tolerance in its prespecified grid, selected
separately in each replication using covariates only. Width is averaged over
finite target intervals only; a dash indicates that all target intervals are
infinite.}
\label{tab:highdim-results}
\end{table}

In HD1, SCP attains nominal coverage (0.901) with finite intervals (Table~\ref{tab:highdim-results}). This is consistent with our low-dimensional results: when the linear outcome model is correctly specified and the errors are homoskedastic, the absolute-residual scores are approximately invariant to the covariate shift, so unweighted calibration remains effective. The selected iso-DRL configuration performs comparably in both coverage and width, whereas CPCG and DRO-CP-OLS are conservative, producing higher coverage with wider intervals.

HD1 also highlights the difference between correct density-ratio model
specification and accurate density-ratio estimation. Although WCP uses a
correctly specified propensity score model, with $p=400$ and only 200
calibration observations and 200 target observations, the estimated density
ratios become too extreme to yield useful intervals: WCP returns only infinite
intervals. Other methods that rely on estimated density ratios also perform
poorly. DRP substantially under-covers (0.552), while WRCP achieves
near-perfect coverage only by returning infinite intervals for 98.87\% of the
target observations. Thus, in contrast to the low-dimensional results,
correct parametric specification alone is insufficient for stable importance
weighting in this high-dimensional regime.

In HD2, SCP coverage falls below nominal (0.870) under nonlinear mean misspecification (Table~\ref{tab:highdim-results}). The selected fixed-grid DRO-CP configuration comes closest to nominal coverage, whereas CPCG and DRO-CP-OLS are more conservative, yielding higher coverage and wider intervals. Both iso-DRL and DRP remain below nominal, with DRP substantially under-covering (0.539).

In HD3, the fitted linear model omits an exponential term aligned with
the direction of the covariate shift. Among the methods
in Table~\ref{tab:highdim-results} that always return finite intervals,
coverage ranges from 0.370 for DRP to 0.611 for DRO-CP-OLS. CPCG improves
on SCP (0.547 versus 0.505) but remains far below 0.90.

Finally, the severe over-coverage of WCP and WRCP (reaching 1.000) does not indicate successful adaptation. WCP returns infinite intervals for every target observation across all three settings, and at the selected radius, WRCP returns infinite intervals for nearly all target observations (about 99\% in HD1--HD3; Table~\ref{tab:highdim-results}). Its reported finite width therefore describes only a very small subset of non-infinite intervals. Together with DRP's severe under-coverage, these results illustrate instability in procedures that rely on estimated density ratios in this $p>n_{\mathrm{cal}}$ regime.

\section{Real data analysis}

\subsection{Data and experimental setup}
We use the Communities and Crime dataset \citep{redmond2002communities}
to examine how the simulation findings extend to prediction with real
covariates and outcomes. The data contain 1,994 US communities, with the
normalized per-capita violent crime rate as the continuous outcome. After
removing identifiers, we retain 122 predictors and impute missing predictor
values using column medians.

Adapting the median-split construction of \citet{joshi2025conformal}, we construct four alternative source--target partitions of the same data using the community population proportions recorded as Black, White, Hispanic, and Asian. For each splitting variable $Z$, communities with $Z\leq\operatorname{median}(Z)$ form the source domain and those with $Z>\operatorname{median}(Z)$ form the target domain, while $Z$ remains among the predictors. 

For each partition, we repeat the random 1:1 source train/calibration split 1,000 times, keeping the source and target domains fixed. As in the simulations, we fit a ridge regression with penalty parameter 1, use absolute-residual scores at nominal coverage 0.90, and compare the same eight methods. We report coverage averaged over all target observations and replications, average width over finite intervals, and the percentage of infinite intervals. Intervals are not truncated to the known outcome support $[0,1]$.

As in the simulations, the fixed-grid DRO-CP, iso-DRL, and WRCP results use
the radius whose average target coverage is closest to 0.90, selected
separately for each method and partition. This is a retrospective benchmark
summary that uses target outcomes, rather than a deployable tuning rule.
We also report DRO-CP with its calibration-based OLS radius estimator.
EB uses relaxed first- and second-moment balance, with the tolerance
selected as the smallest value in a prespecified grid that yields feasible
solutions in all 1,000 replications. Preprocessing, tuning
parameters, and additional DRO-CP results are detailed in
Appendix~\ref{sec:communities-crime-details}.

\subsection{Results}

\begin{table}[htbp]
\centering
\scriptsize
\renewcommand{\arraystretch}{1.05}
\resizebox{\textwidth}{!}{%
\begin{tabular}{l r @{\hspace{18pt}} rr @{\hspace{18pt}} c @{\hspace{18pt}} r @{\hspace{18pt}} rrrr}
\toprule
 & \multicolumn{9}{c}{\textbf{Panel A: coverage}} \\
\cmidrule(lr){2-10}
 & \multicolumn{1}{c}{\emph{Baseline}}
 & \multicolumn{2}{c}{\emph{Weight-based}}
 & \multicolumn{1}{c}{\emph{Estimating-equation}}
 & \multicolumn{1}{c}{\emph{Conditional}}
 & \multicolumn{4}{c}{\emph{Distributionally robust}} \\
\cmidrule(lr){2-2}\cmidrule(lr){3-4}\cmidrule(lr){5-5}\cmidrule(lr){6-6}\cmidrule(lr){7-10}
\textbf{Split variable} & \textbf{SCP} & \textbf{WCP} & \textbf{EB} & \multicolumn{1}{c}{\textbf{DRP}} & \textbf{CPCG} & \textbf{DRO-CP-OLS} & \textbf{DRO-CP} & \textbf{iso-DRL} & \textbf{WRCP} \\
\midrule
Black & 0.618 & 0.956 & 0.709 & 0.808 & 1.000 & 0.761 & 0.834 & 0.739 & 1.000 \\
White & 0.981 & 0.973 & 0.919 & 0.964 & 1.000 & 0.991 & 0.986 & 0.981 & 1.000 \\
Hispanic & 0.851 & 0.962 & 0.820 & 0.832 & 1.000 & 0.949 & 0.903 & 0.870 & 1.000 \\
Asian & 0.931 & 0.966 & 0.914 & 0.893 & 1.000 & 0.977 & 0.953 & 0.932 & 1.000 \\
\midrule
 & \multicolumn{9}{c}{\textbf{Panel B: average finite width}} \\
\cmidrule(lr){2-10}
 & \multicolumn{1}{c}{\emph{Baseline}}
 & \multicolumn{2}{c}{\emph{Weight-based}}
 & \multicolumn{1}{c}{\emph{Estimating-equation}}
 & \multicolumn{1}{c}{\emph{Conditional}}
 & \multicolumn{4}{c}{\emph{Distributionally robust}} \\
\cmidrule(lr){2-2}\cmidrule(lr){3-4}\cmidrule(lr){5-5}\cmidrule(lr){6-6}\cmidrule(lr){7-10}
\textbf{Split variable} & \textbf{SCP} & \textbf{WCP} & \textbf{EB} & \multicolumn{1}{c}{\textbf{DRP}} & \textbf{CPCG} & \textbf{DRO-CP-OLS} & \textbf{DRO-CP} & \textbf{iso-DRL} & \textbf{WRCP} \\
\midrule
Black & 0.258 & 0.492 & 0.343 & 0.477 & 1.937 & 0.411 & 0.527 & 0.384 & 0.932 \\
White & 0.575 & 0.489 & 0.399 & 0.483 & 2.162 & 0.746 & 0.630 & 0.573 & 0.663 \\
Hispanic & 0.444 & 0.478 & 0.396 & 0.442 & 2.049 & 0.741 & 0.558 & 0.486 & 0.796 \\
Asian & 0.513 & 0.508 & 0.475 & 0.442 & 2.104 & 0.728 & 0.585 & 0.520 & 0.797 \\
\midrule
 & \multicolumn{9}{c}{\textbf{Panel C: infinite intervals (\%)}} \\
\cmidrule(lr){2-10}
 & \multicolumn{1}{c}{\emph{Baseline}}
 & \multicolumn{2}{c}{\emph{Weight-based}}
 & \multicolumn{1}{c}{\emph{Estimating-equation}}
 & \multicolumn{1}{c}{\emph{Conditional}}
 & \multicolumn{4}{c}{\emph{Distributionally robust}} \\
\cmidrule(lr){2-2}\cmidrule(lr){3-4}\cmidrule(lr){5-5}\cmidrule(lr){6-6}\cmidrule(lr){7-10}
\textbf{Split variable} & \textbf{SCP} & \textbf{WCP} & \textbf{EB} & \multicolumn{1}{c}{\textbf{DRP}} & \textbf{CPCG} & \textbf{DRO-CP-OLS} & \textbf{DRO-CP} & \textbf{iso-DRL} & \textbf{WRCP} \\
\midrule
Black & 0.00 & 52.14 & 0.00 & 0.00 & 0.00 & 0.00 & 0.00 & 0.00 & 99.35 \\
White & 0.00 & 56.83 & 0.00 & 0.00 & 0.00 & 0.00 & 0.00 & 0.00 & 98.52 \\
Hispanic & 0.00 & 55.54 & 0.00 & 0.00 & 0.00 & 0.00 & 0.00 & 0.00 & 99.86 \\
Asian & 0.00 & 47.19 & 0.00 & 0.00 & 0.00 & 0.00 & 0.00 & 0.00 & 99.48 \\
\bottomrule
\end{tabular}%
}
\caption{Communities and Crime results. Row labels identify the
population-proportion variable defining each median split. The method order
and panels match Tables~\ref{tab:low-dimensional-results}
and~\ref{tab:highdim-results}. DRO-CP-OLS uses a calibration-based adaptive
radius; DRO-CP, iso-DRL, and WRCP use the grid radius with empirical target
coverage closest to 0.90. EB tolerances are selected by optimization
feasibility. Width is averaged over finite target intervals only. Selected tuning parameters
and SVM-based DRO-CP results are reported in
Appendix~\ref{sec:communities-crime-details}.}
\label{tab:communities-crime-results}
\end{table}

WCP and WRCP over-cover across all four partitions (Table~\ref{tab:communities-crime-results}). WCP returns infinite intervals for roughly half of the target observations, while WRCP exhibits even more pronounced over-coverage, with coverage near 1.000 and nearly all intervals infinite. These results echo the high-dimensional simulations, where both methods over-cover while producing predominantly infinite intervals. CPCG also over-covers, attaining coverage of 1.000 with finite intervals whose average widths exceed the full normalized outcome range of $[0,1]$. For all three methods, the conservative coverage is accompanied by limited interval informativeness.

Among the remaining methods, coverage varies substantially across the source--target partitions (Table~\ref{tab:communities-crime-results}). SCP under-covers on the Black and Hispanic splits but is conservative on the White and Asian splits. Within the examined radius grid, fixed-grid DRO-CP reaches near-nominal coverage on the Hispanic split but remains below nominal on the Black split, while DRP is close to nominal on the Asian split and under-covers on the Black and Hispanic splits.

EB performs well on the White and Asian splits, combining near-nominal coverage with finite intervals throughout. On the White split, it achieves both the coverage closest to nominal and the smallest average finite width among all reported configurations; on the Asian split, it is both narrower and closer to nominal than SCP. However, EB still under-covers on the Black and Hispanic splits.

These results demonstrate that adaptation under source--target support
separation can yield useful prediction intervals, but performance depends
on the partition. No evaluated configuration consistently combines coverage
close to the nominal level with informative intervals across all four
partitions. Assessing adaptation therefore requires joint consideration
of coverage, finite interval width, and the frequency of infinite intervals.

\section{Discussion}

We benchmarked eight conformal calibration procedures for covariate shift
across low-dimensional and high-dimensional simulations, and in a real-data
example. No method consistently combined near-nominal target coverage with
informative intervals across all three regimes. The results highlight three
practical challenges: instability in estimating propensity scores in high
dimensions, challenges of maintaining effective covariate balance in high dimensions, and sensitivity to the
robustness radius.

\paragraph{Instability of propensity-score-based methods in high dimensions.}
Methods that rely on estimated propensity scores were particularly unstable
in our high-dimensional experiments. With 400 covariates and only 200
calibration observations, WCP returned infinite intervals for every target
observation, while WRCP returned infinite intervals for 98.87--99.28\% of
target observations at the selected radii. Their near-perfect coverage
therefore provided little useful information about individual outcomes. This
behavior occurred even though the logistic propensity model used by WCP was
correctly specified, showing that correct specification alone was insufficient in this high-dimensional regime. DRP exhibited a
different form of instability, with coverage between 0.370 and 0.552.
Together, these findings indicate that propensity-score estimation can become
a major practical limitation in high-dimensional conformal prediction,
producing either uninformative over-coverage or substantial under-coverage
depending on how the estimated nuisance functions enter calibration.

\paragraph{Entropy balancing: strong low-dimensional performance and challenges in high dimensions.}
EB performed well in the low-dimensional simulations, attaining near-nominal coverage with finite intervals throughout and widths comparable to those of WCP under a correctly specified propensity score model. Once the balancing functions are
specified, EB constructs weights directly from covariate moment constraints,
without requiring a propensity score model or a robustness radius. In these
experiments, exact balance of the first and raw second moments was feasible,
so no balance tolerance needed to be tuned. These results support EB as a
useful approach when the chosen moments capture relevant differences between
the source and target populations and can be balanced with the available
calibration sample.

Extending this approach to high dimensions introduces a feasibility problem. Matching the first and raw second moments of 400 covariates imposes 800 moment constraints on only 200 calibration weights, making exact balance infeasible in our experiments. We therefore allowed coordinatewise discrepancies between the weighted source and target moments, selecting the smallest feasible tolerance from a prespecified grid using covariates only. Although this relaxation yielded feasible solutions and finite intervals in every replication, it did not recover the low-dimensional performance: across HD1--HD3, EB coverage remained slightly below that of SCP (Table~\ref{tab:highdim-results}). Restoring feasibility alone was therefore insufficient for effective calibration. A promising direction is to balance a smaller set of covariates or a feature mapping that captures variation in the nonconformity score and the relevant aspects of the shift, reducing the number of constraints while retaining the information needed for adaptation.

\paragraph{Distributional robustness and radius selection.}
The distributionally robust methods offer an explicit way to adjust
conservativeness, but their usefulness depends on the radius. In Setting~3,
increasing the DRO-CP radius across the evaluated grid raised coverage from
0.831 to 0.896 and average finite width from 21.35 to 30.44. Over the same
grid, iso-DRL remained below nominal, while WRCP became increasingly
conservative. These patterns show why performance at a single radius
provides an incomplete assessment of the coverage--efficiency tradeoff. They
also motivate distinguishing the retrospective radius choices reported in
our tables, which use target outcomes, from procedures available in
deployment. The calibration-based OLS radius estimator for DRO-CP provides
one such procedure, but its under-coverage in Setting~3 and HD3 shows that
adaptive radius selection remains challenging.

Distributional robustness also does not eliminate every difficulty
associated with nuisance estimation. DRO-CP does not require a
propensity score model, whereas iso-DRL and WRCP retain dependence on
estimated density ratios. Their performance can therefore reflect both
radius selection and estimation error. Moreover, the methods use different
divergences, so equal numerical radii do not represent equivalent uncertainty
sets. Future work should develop and evaluate radius-selection procedures
using source labels and target covariates, with attention to both coverage
and the informativeness of the resulting intervals.

\paragraph{Recommendations for practice.}
These results suggest four working rules. First, examine whether the scores
vary with the covariates that drive the shift before choosing an adaptation
method; a better outcome model or score can reduce the need for a
correction. Second, we recommend considering EB for low-dimensional problems
with adequate source--target overlap and feasible balancing constraints. In
our low-dimensional simulations, EB achieved near-nominal coverage with
informative finite intervals, without requiring a propensity score model or
a robustness radius. Its effectiveness still depends on the choice of
balancing functions and how well they capture relevant differences between
the source and target populations. Third, when the dimension approaches or
exceeds the calibration sample size, or when the source and target supports
separate, no evaluated method was reliable. Fourth, coverage should not be reported alone. Several
of the highest coverage values in this benchmark came from infinite intervals
or from finite intervals wider than the outcome range, so coverage, finite
width, and the frequency of infinite intervals need to be read jointly.

\paragraph{Limitations.}
Our findings are specific to the evaluated configurations and implementations. The
experiments use continuous outcomes, ridge regression predictors,
absolute-residual scores, and nominal coverage 0.90; different predictors or
scores could change the comparison. The simulations impose pure covariate
shift and do not assess protection against changes in the conditional
outcome distribution. In the high-dimensional experiments, strong tilting of
a finite pool produces heavily duplicated target observations, so the
effects of dimensionality and target-sample concentration are not isolated.
The real-data evidence is limited to one dataset with constructed
partitions that violate source--target overlap. Broader evaluation with
alternative scores, naturally occurring shifts, and conditional distribution
changes would help establish how far these findings extend.

\section*{Code availability}
We provide a unified Python package implementing eight conformal prediction methods, along with the analysis scripts needed to reproduce the results presented in this study. The code is publicly available at \url{https://github.com/YiminZhao97/conformal-cs}.

\clearpage
\raggedbottom
\bibliographystyle{plainnat}
\bibliography{references}

\clearpage
\appendix

\setcounter{table}{0}
\setcounter{figure}{0}
\renewcommand{\thetable}{S\arabic{table}}
\renewcommand{\thefigure}{S\arabic{figure}}
\renewcommand{\theHtable}{S\arabic{table}}
\renewcommand{\theHfigure}{S\arabic{figure}}

\begin{center}
  \Large\bfseries Supplementary Material
\end{center}

\section{Pseudocode}
In this section, we provide pseudocode for each method. For illustration, we assume a continuous outcome and use the absolute residual as the nonconformity score.

\begin{algorithm}[!htbp]
\caption{Split Conformal Prediction (SCP) }
\begin{algorithmic}[1]
\State \textbf{Input:}
\State \quad Labeled source data $\mathcal{D}_P$ ($n_1$ data points)
\State \quad Unlabeled target data $\mathcal{D}_Q$ ($n_2$ data points)
\State \quad Split proportion $\kappa$ for training/calibration split
\State \quad Target coverage level $1-\alpha$
\State \quad Learning algorithm for base model $\mathcal{A}$
\State \textbf{Output:} Valid prediction sets $\hat{C}_\alpha(x)$ for the $n_2$ unlabeled points

\State
\State \textbf{Step 1: Split labeled data and train base model}
\State Randomly split $\mathcal{D}_P$ into training set $\mathcal{D}_P^{\text{train}}$ (proportion $\kappa$) and calibration set $\mathcal{D}_P^{\text{cal}}$ (proportion $1-\kappa$)
\State Train base model: $\mathcal{A}.fit(\mathcal{D}_P^{\text{train}})$

\State
\State \textbf{Step 2: Compute nonconformity scores on calibration set}
\State Predict on calibration set: $\hat{y}_i \gets \mathcal{A}.predict(x_i)$ for all $x_i \in \mathcal{D}_P^{\text{cal}}$
\State Compute scores: $S_i \gets |y_i - \hat{y}_i|$ for $i = 1, \ldots, n_{\text{cal}}$

\State
\State \textbf{Step 3: Compute the conformal quantile}
\State Compute quantile level: $q \gets \lceil (1-\alpha)(n_{\text{cal}}+1) \rceil / n_{\text{cal}}$
\State Find conformal threshold: $\hat{q}_\alpha \gets$ $q$-th quantile of $\{S_1, \ldots, S_{n_{\text{cal}}}\}$

\State
\State \textbf{Step 4: Construct prediction intervals for test points}
\State Predict on target: $\hat{y}_j \gets \mathcal{A}.predict(x_j)$ for all $x_j \in \mathcal{D}_Q$
\For{each test point $x_j \in \mathcal{D}_Q$, $j = 1, \ldots, n_2$}
    \State Construct interval: $\hat{C}_\alpha(x_j) \gets [\hat{y}_j - \hat{q}_\alpha, \hat{y}_j + \hat{q}_\alpha]$
\EndFor
\State \Return $\{\hat{C}_\alpha(x_j)\}_{j=1}^{n_2}$
\end{algorithmic}
\end{algorithm}

\begin{algorithm}[!htbp]
\caption{Weighted Conformal Prediction (WCP) \citep{tibshirani2019conformal}}
\begin{algorithmic}[1]
\State \textbf{Input:}
\State \quad Labeled source data $\mathcal{D}_P$ ($n_1$ data points)
\State \quad Unlabeled target covariates $\mathcal{D}_Q = \{x_j^Q\}_{j=1}^{n_2}$
\State \quad Split proportion $\kappa$ for training/calibration split
\State \quad Target coverage level $1-\alpha$
\State \quad Learning algorithms for base model $\mathcal{A}$ and weight estimator $\mathcal{W}$ (logistic regression or random forest) to estimate density ratio
\State \textbf{Output:} Valid prediction sets $\hat{C}_\alpha(x)$ for the $n_2$ unlabeled points

\State
\State \textbf{Step 1: Split labeled data and train base model}
\State Randomly split $\mathcal{D}_P$ into training set $\mathcal{D}_P^{\text{train}}$ (proportion $\kappa$) and calibration set $\mathcal{D}_P^{\text{cal}} = \{(x_i,y_i)\}_{i=1}^{n_{\text{cal}}}$ (proportion $1-\kappa$)
\State Train base model: $\mathcal{A}.fit(\mathcal{D}_P^{\text{train}})$

\State
\State \textbf{Step 2: Estimate density ratio weights}
\State Fit classifier $\mathcal{W}$ to the pooled covariates from $\mathcal{D}_P^{\text{cal}}$ (label $T=0$) and $\mathcal{D}_Q$ (label $T=1$)
\For{each calibration or target covariate $x$}
    \State $\hat p(x) \gets \text{clip}\big(\widehat{\mathbb{P}}_{\mathcal{W}}(T=1\mid x), \epsilon, 1-\epsilon\big)$ \Comment{$\epsilon = 0.01$}
    \State $\hat w(x) \gets \hat p(x)/(1-\hat p(x))$
\EndFor

\State
\State \textbf{Step 3: Compute nonconformity scores on the calibration set}
\State Predict on the calibration set: $\hat{y}_i \gets \mathcal{A}.predict(x_i)$ for $i = 1, \ldots, n_{\text{cal}}$
\State Compute scores: $S_i \gets |y_i - \hat{y}_i|$ for $i = 1, \ldots, n_{\text{cal}}$

\State
\State \textbf{Step 4: Construct prediction intervals for each test point}
\For{each test point $x_j^Q$, $j = 1, \ldots, n_2$}
    \State Predict $\hat{y}_j^Q \gets \mathcal{A}.predict(x_j^Q)$
    \State Compute total weight: $W_j \gets \sum_{i=1}^{n_{\text{cal}}} \hat w(x_i) + \hat w(x_j^Q)$
    \State Set $\pi_i \gets \frac{\hat w(x_i)}{W_j}$ for $i = 1, \ldots, n_{\text{cal}}$ and $\pi_{n_{\text{cal}}+1} \gets \frac{\hat w(x_j^Q)}{W_j}$
    \State Augment scores: $\tilde{S} \gets [S_1, \ldots, S_{n_{\text{cal}}}, \infty]$
    \State Augment probabilities: $\tilde{\pi} \gets [\pi_1, \ldots, \pi_{n_{\text{cal}}}, \pi_{n_{\text{cal}}+1}]$
    \State Sort $\tilde{S}$ in ascending order and apply the same permutation to $\tilde{\pi}$
    \State Compute cumulative probabilities: $C_k \gets \sum_{\ell=1}^k \tilde{\pi}_{\ell}$
    \State Find quantile index: $k^* \gets \min\{k : C_k \geq 1-\alpha\}$
    \State Set quantile: $q_j \gets \tilde{S}_{k^*}$
    \State Construct interval: $\hat{C}_\alpha(x_j^Q) \gets [\hat{y}_j^Q - q_j, \hat{y}_j^Q + q_j]$
\EndFor
\State \Return $\{\hat{C}_\alpha(x_j^Q)\}_{j=1}^{n_2}$
\end{algorithmic}
\end{algorithm}

\begin{algorithm}[H]
\caption{Doubly Robust Prediction (DRP) \citep{yang2024doubly}}
\begin{algorithmic}[1]
\State \textbf{Input:}
\State \quad Labeled source data $\mathcal{D}_P$ ($n_1$ data points, tagged $T=0$)
\State \quad Unlabeled target data $\mathcal{D}_Q$ ($n_2$ data points, tagged $T=1$)
\State \quad Target coverage level $1-\alpha$
\State \quad Learning algorithms for the prediction model $\mathcal{A}$ and the nuisance functions $\pi$ and $m$
\Statex \quad \citet{yang2024doubly} use Super Learner \citep{van2007super} with random forests and generalized linear models to estimate the nuisance functions.
\State \textbf{Output:} Prediction sets $\hat{C}_\alpha(x)$ for the $n_2$ unlabeled target points

\Statex
\State \textbf{Step 1: Split the data}
\State Randomly split each domain into training and calibration samples.
\State Pool the training samples into $\mathcal{D}_1$ and the calibration samples into $\mathcal{D}_2$, with index sets $\mathcal{I}_1$ and $\mathcal{I}_2$, respectively.

\Statex
\State \textbf{Step 2: Fit the prediction model and compute nonconformity scores}
\State Fit $\hat{\mu}$ using $\mathcal{A}$ on the labeled observations in $\mathcal{D}_1$.
\State Define $s(x,y)=|y-\hat{\mu}(x)|$.
\For{each $i\in\mathcal{I}_1\cup\mathcal{I}_2$ with $T_i=0$}
    \State $S_i \gets s(X_i,Y_i)$
\EndFor

\Statex
\State \textbf{Step 3: Estimate the nuisance functions}
\State Fit a domain classifier to $(X_i,T_i)$ for all $i\in\mathcal{I}_1\cup\mathcal{I}_2$. Clip the fitted target probabilities $\hat{p}(x)$ to $[0.1,0.9]$ and compute the domain odds $\hat{\pi}(x)=\hat{p}(x)/(1-\hat{p}(x))$.
\State For each candidate threshold $t$, estimate $m(t,x)=\mathbb{P}(S\leq t\mid X=x)$ by regressing $\mathbbm{1}\{S_i\leq t\}$ on $X_i$ for all $i\in\mathcal{I}_1\cup\mathcal{I}_2$ with $T_i=0$. Denote the fitted probability by $\hat m(t,x)$.

\Statex
\State \textbf{Step 4: Calibrate the threshold on $\mathcal{D}_2$}
\State Find the smallest $t$ such that $\widehat{\Psi}_{\mathrm{DR}}(t)\geq 0$ and denote it by $\hat t_\alpha$, where
\[
\begin{aligned}
\widehat{\Psi}_{\mathrm{DR}}(t)
&=\frac{1}{|\mathcal{I}_2|}\sum_{i\in\mathcal{I}_2}\Big(
\mathbbm{1}\{T_i=0\}\hat{\pi}(X_i)
\big[\mathbbm{1}\{S_i\leq t\}-\hat m(t,X_i)\big]\\
&\qquad\qquad\qquad+\mathbbm{1}\{T_i=1\}
\big[\hat m(t,X_i)-(1-\alpha)\big]\Big).
\end{aligned}
\]
\Statex We approximate the threshold using \texttt{root\_scalar()} in Python. \citet{yang2024doubly} use \texttt{uniroot()} in R.

\Statex
\State \textbf{Step 5: Construct prediction sets}
\State \Return $\hat{C}_\alpha(x)=\{y:s(x,y)\leq \hat t_\alpha\}$ for each $x\in\mathcal{D}_Q$.
\end{algorithmic}
\smallskip
\noindent\textit{Note:} Split DRP uses separate samples for model fitting
and calibration, whereas Full DRP uses the entire sample for both.
We follow the implementation labeled ``Full DRP'' in the authors'
simulation code, which retains the training--calibration split for
prediction model fitting and threshold calibration while estimating
both nuisance functions using the combined samples.
\end{algorithm}

\begin{algorithm}[H]
\caption{Conformal Prediction with Conditional Guarantees (CPCG) \citep{gibbs2025conformal}}
\begin{algorithmic}[1]
\State \textbf{Input:}
\State \quad Labeled source data $\mathcal{D}_P$ ($n_1$ data points, tagged $T=0$)
\State \quad Unlabeled target data $\mathcal{D}_Q$ ($n_2$ data points, tagged $T=1$)
\State \quad Split proportion $\kappa$ for training/calibration split
\State \quad Target coverage level $1-\alpha$
\State \quad Learning algorithm for base model $\mathcal{A}$
\State \quad Function class $\mathcal{F}$ (e.g., $\{\Phi(\cdot)^\top\beta : \beta \in \mathbb{R}^d\}$)
\State \quad Regularization parameter $\lambda \geq 0$ and penalty $R(g)$
\State \textbf{Output:} Valid prediction sets $\hat{C}_\alpha(x)$ for the $n_2$ unlabeled points

\State
\State \textbf{Step 1: Split labeled data, train base model, and compute nonconformity scores}
\State Randomly split $\mathcal{D}_P$ into training set $\mathcal{D}_P^{\text{train}}$ (proportion $\kappa$) and calibration set $\mathcal{D}_P^{\text{cal}}$ (proportion $1-\kappa$)
\State Train base model: $\mathcal{A}.fit(\mathcal{D}_P^{\text{train}})$
\State Predict on calibration set: $\hat{y}_i \gets \mathcal{A}.predict(x_i)$ for all $x_i \in \mathcal{D}_P^{\text{cal}}$
\State Compute scores: $S_i \gets |y_i - \hat{y}_i|$ for $i = 1, \ldots, n_{\text{cal}}$

\State
\State \textbf{Step 2: Define the Augmented Pinball Loss objective}
\State For a test point $X_{n_{\text{cal}}+1}$ and candidate score $S$, define the loss $\ell_\alpha(\theta, S)$:
\State $\ell_\alpha(\theta, S) = \begin{cases} (1-\alpha)(S-\theta) & \text{if } S \geq \theta \\ \alpha(\theta - S) & \text{if } S < \theta \end{cases}$
\State Objective: $\hat{g}_S \gets \operatorname*{argmin}_{g \in \mathcal{F}} \frac{1}{n_{\text{cal}}+1} \left[ \sum_{i=1}^{n_{\text{cal}}} \ell_\alpha(g(X_i), S_i) + \ell_\alpha(g(X_{n_{\text{cal}}+1}), S) \right] + \lambda R(g)$

\State
\State \textbf{Step 3: Solve via Dual Formulation for each test point}
\For{each test point $x_j \in \mathcal{D}_Q$, $j = 1, \ldots, n_2$}
    \State Set $X_{n_{\text{cal}}+1} = x_j$
    \State Solve the dual program for a range of candidate values $S$:
    \State $\eta^S \gets \operatorname*{argmax}_{\eta \in \mathbb{R}^{n_{\text{cal}}+1}} \sum_{i=1}^{n_{\text{cal}}} \eta_i S_i + \eta_{n_{\text{cal}}+1}S - \mathcal{R}^*(\eta)$
    \State \quad subject to: $-\alpha \leq \eta_i \leq 1-\alpha$ for all $i=1, \dots, n_{\text{cal}}+1$
    \State \quad where $\mathcal{R}^*(\eta) = -\min_{g \in \mathcal{F}} \{(n_{\text{cal}}+1)\lambda R(g) - \sum_{i=1}^{n_{\text{cal}}+1} \eta_i g(X_i)\}$

    \State
    \State \textbf{Step 4: Find critical threshold and form set}
    \State Find critical score: $S_j^* \gets \sup\{S : \eta_{n_{\text{cal}}+1}^S < 1-\alpha\}$
    \State \Comment{Performed via binary search or LP sensitivity analysis}
    \State Construct set: $\hat{C}_\alpha(x_j) \gets \{y : |y - \mathcal{A}.predict(x_j)| \leq S_j^*\}$
\EndFor

\State \Return $\{\hat{C}_\alpha(x_j)\}_{j=1}^{n_2}$
\end{algorithmic}
\end{algorithm}

\begin{algorithm}[H]
\caption{Worst-Case Conformal Prediction under $f$-divergence Shift (DRO-CP) \citep{cauchois2024robust}}
\begin{algorithmic}[1]
\State \textbf{Input:}
\State \quad Labeled source data $\mathcal{D}_P$ ($n_1$ points)
\State \quad Unlabeled target data $\mathcal{D}_Q$ ($n_2$ points)
\State \quad Split proportion $\kappa$ for training/calibration split
\State \quad Target coverage level $1-\alpha$
\State \quad $f$-divergence $f$ (e.g., $\chi^2$, TV, KL) and radius $\rho$
\State \quad Learning algorithm for base model $\mathcal{A}$
\State \textbf{Output:} Robust prediction sets $\hat{C}_\alpha(x)$ for the $n_2$ unlabeled points

\State
\State \textbf{Step 1: Split labeled data and train base model}
\State Randomly split $\mathcal{D}_P$ into training set $\mathcal{D}_P^{\text{train}}$ (proportion $\kappa$) and calibration set $\mathcal{D}_P^{\text{cal}}$ (proportion $1-\kappa$), with $|\mathcal{D}_P^{\text{cal}}| = n_{\text{cal}}$
\State Train base model: $\mathcal{A}.fit(\mathcal{D}_P^{\text{train}})$

\State
\State \textbf{Step 2: Compute nonconformity scores on calibration set}
\State Predict on calibration set: $\hat{y}_i \gets \mathcal{A}.predict(x_i)$ for all $x_i \in \mathcal{D}_P^{\text{cal}}$
\State Compute scores: $S_i \gets |y_i - \hat{y}_i|$ for $i = 1, \ldots, n_{\text{cal}}$

\State
\State \textbf{Step 3: Compute inflated quantile level via $f$-divergence ball}
\State Set the target level $\tau \gets 1-\alpha$
\State Define 
$\;g_{f,\rho}(\beta) := \inf\!\left\{z\in[0,1] : \beta\, f\!\left(\tfrac{z}{\beta}\right) + (1-\beta)\, f\!\left(\tfrac{1-z}{1-\beta}\right) \le \rho\right\}$
\State Compute inflated level $\tau^* \gets g_{f,\rho}^{-1}(\tau) = \sup\{\beta\in[0,1]: g_{f,\rho}(\beta) \le \tau\}$ \Comment{closed form if $f=\chi^2$ or TV; else bisection on $\beta$}

\State
\State \textbf{Step 4: Compute the robust conformal threshold}
\State Set the quantile index $k^* \gets 1 + \lceil (n_{\text{cal}}-1)\tau^* \rceil$
\State Robust threshold: $\hat{q}_{\alpha,\rho} \gets S_{(k^*)}$ \Comment{$k^*$-th order statistic of $\{S_i\}$}

\State
\State \textbf{Step 5: Construct prediction intervals for test points}
\State Predict on target: $\hat{y}_j \gets \mathcal{A}.predict(x_j)$ for all $x_j \in \mathcal{D}_Q$
\For{each test point $x_j \in \mathcal{D}_Q$, $j = 1, \ldots, n_2$}
    \State Construct interval: $\hat{C}_\alpha(x_j) \gets [\hat{y}_j - \hat{q}_{\alpha,\rho},\; \hat{y}_j + \hat{q}_{\alpha,\rho}]$
\EndFor
\State \Return $\{\hat{C}_\alpha(x_j)\}_{j=1}^{n_2}$
\end{algorithmic}
\end{algorithm}

\begin{algorithm}[H]
\caption{Isotonic Distributionally Robust Conformal Prediction (iso-DRL) \citep{gui2024distributionally}}
\begin{algorithmic}[1]
\State \textbf{Input:}
\State \quad Labeled source data $\mathcal{D}_P$ ($n_1$ data points)
\State \quad Unlabeled target data $\mathcal{D}_Q$ ($n_2$ data points)
\State \quad Split proportions for training/calibration/risk-evaluation splits
\State \quad Target coverage level $1-\alpha$
\State \quad KL-divergence radius $\rho$ and density-ratio upper bound $\Omega$
\State \quad Learning algorithms for base model $\mathcal{A}$ and weight estimator $\mathcal{W}$ (logistic regression or random forest)
\State \textbf{Output:} Robust prediction sets $\hat{C}_\alpha(x)$ for the $n_2$ unlabeled points

\State
\State \textbf{Step 1: Estimate an initial density ratio}
\State Combine source and target covariates: $X_{\mathrm{combined}} \gets \mathcal{D}_P \cup \mathcal{D}_Q$
\State Create labels: $y_{\mathrm{combined}} \gets [0, \ldots, 0, 1, \ldots, 1]$ (0 for source, 1 for target)
\State Train classifier: $\mathcal{W}.fit(X_{\mathrm{combined}}, y_{\mathrm{combined}})$
\State Estimate the target-domain probability $p(x)$ using $\mathcal{W}$ and clip it to $[\epsilon, 1-\epsilon]$ \Comment{$\epsilon = 10^{-6}$}
\State Form the initial density-ratio estimate $\hat{w}_0(x) \gets p(x)/(1-p(x))$

\State
\State \textbf{Step 2: Split labeled data and train base model}
\State Randomly split $\mathcal{D}_P$ into training set $\mathcal{D}_P^{\mathrm{train}}$, calibration set $\mathcal{D}_P^{\mathrm{cal}}$, and risk-evaluation set $\mathcal{D}_P^{\mathrm{risk}}$
\State Train base model: $\mathcal{A}.fit(\mathcal{D}_P^{\mathrm{train}})$
\State Predict on calibration and risk-evaluation sets using $\mathcal{A}$
\State Compute calibration scores $S_i^{\mathrm{cal}} \gets |y_i-\hat{y}_i|$ for $(x_i,y_i)\in\mathcal{D}_P^{\mathrm{cal}}$
\State Compute risk-evaluation scores $S_i^{\mathrm{risk}} \gets |y_i-\hat{y}_i|$ for $(x_i,y_i)\in\mathcal{D}_P^{\mathrm{risk}}$, $i=1,\ldots,n_{\mathrm{risk}}$

\State
\State \textbf{Step 3: Estimate the iso-DRL excess risk at the nominal level}
\State Compute the nominal CP threshold $q_\alpha$ as the $\lceil(1-\alpha)(n_{\mathrm{cal}}+1)\rceil/n_{\mathrm{cal}}$ quantile of $\{S_i^{\mathrm{cal}}\}_{i=1}^{n_{\mathrm{cal}}}$
\State Compute observed miscoverage risks on $\mathcal{D}_P^{\mathrm{risk}}$: $r_i \gets \mathbbm{1}\{S_i^{\mathrm{risk}} > q_\alpha\}$ for $i=1,\ldots,n_{\mathrm{risk}}$
\State Run isotonic regression of $(r_i)_{i=1}^{n_{\mathrm{risk}}}$ on $(\hat{w}_0(x_i))_{i=1}^{n_{\mathrm{risk}}}$ to obtain projected risks $(r_i^{\mathrm{iso}})_{i=1}^{n_{\mathrm{risk}}}$
\State Solve the KL-constrained robust optimization problem:
\Statex
\[
\hat{\Delta}_{\mathrm{iso}}(\alpha)
\gets
\max_{0\leq w_i\leq \Omega}
\frac{1}{n_{\mathrm{risk}}}\sum_{i=1}^{n_{\mathrm{risk}}}(w_i-1)r_i^{\mathrm{iso}}
\]
\Statex
\[
\text{subject to}\quad
\frac{1}{n_{\mathrm{risk}}}\sum_{i=1}^{n_{\mathrm{risk}}}w_i=1,
\qquad
\frac{1}{n_{\mathrm{risk}}}\sum_{i=1}^{n_{\mathrm{risk}}}w_i\log w_i\leq \rho .
\]
\State Compute the adjusted miscoverage level: $\alpha_{\mathrm{iso}} \gets \max\{0,\alpha-\hat{\Delta}_{\mathrm{iso}}(\alpha)\}$

\State
\State \textbf{Step 4: Construct the final iso-DRL intervals}
\If{$\alpha_{\mathrm{iso}}=0$}
    \State Set the adjusted threshold $q_{\alpha_{\mathrm{iso}}} \gets \infty$
\Else
    \State Compute the adjusted threshold $q_{\alpha_{\mathrm{iso}}}$ as the $\lceil(1-\alpha_{\mathrm{iso}})(n_{\mathrm{cal}}+1)\rceil/n_{\mathrm{cal}}$ quantile of $\{S_i^{\mathrm{cal}}\}_{i=1}^{n_{\mathrm{cal}}}$
\EndIf
\State Predict on target: $\hat{y}_j \gets \mathcal{A}.predict(x_j)$ for all $x_j\in\mathcal{D}_Q$
\For{each test point $x_j \in \mathcal{D}_Q$, $j=1,\ldots,n_2$}
    \State Construct interval: $\hat{C}_\alpha(x_j) \gets [\hat{y}_j-q_{\alpha_{\mathrm{iso}}},\; \hat{y}_j+q_{\alpha_{\mathrm{iso}}}]$
\EndFor
\State \Return $\{\hat{C}_\alpha(x_j)\}_{j=1}^{n_2}$
\end{algorithmic}
\end{algorithm}

\begin{algorithm}[H]
\caption{Weighted Robust Conformal Prediction (WRCP) \citep{ai2024not}}
\begin{algorithmic}[1]
\State \textbf{Input:}
\State \quad Labeled source data $\mathcal{D}_P$ ($n_1$ data points)
\State \quad Unlabeled target data $\mathcal{D}_Q$ ($n_2$ data points)
\State \quad Split proportion $\kappa$ for training/calibration split
\State \quad Target coverage level $1-\alpha$
\State \quad $f$-divergence $f$ (e.g., $\chi^2$, TV, KL) and radius $\rho$
\State \quad Learning algorithm for base model $\mathcal{A}$
\State \quad \textit{(Optional)} likelihood ratio $w(x)$; if unknown, a weight estimator $\mathcal{W}$ (logistic regression or random forest)
\State \textbf{Output:} Robust prediction sets $\hat{C}_{f,\rho}(x_j)$ for the $n_2$ unlabeled points

\State
\State \textbf{Step 1: Split labeled data and train base model}
\State Randomly split $\mathcal{D}_P$ into training set $\mathcal{D}_P^{\text{train}}$ (proportion $\kappa$) and calibration set $\mathcal{D}_P^{\text{cal}}$ (proportion $1-\kappa$), with $|\mathcal{D}_P^{\text{cal}}| = n_{\text{cal}}$
\State Train base model: $\mathcal{A}.fit(\mathcal{D}_P^{\text{train}})$

\State
\State \textbf{Step 2: Compute nonconformity scores on calibration set}
\State Predict on calibration set: $\hat{y}_i \gets \mathcal{A}.predict(x_i)$ for all $x_i \in \mathcal{D}_P^{\text{cal}}$
\State Compute scores: $S_i \gets |y_i - \hat{y}_i|$ for $i = 1, \ldots, n_{\text{cal}}$

\State
\State \textbf{Step 3: Compute the inflated quantile level via $f$-divergence ball}
\State Define $\;g_{f,\rho}(\beta) := \inf\!\left\{z\in[0,1] : \beta\, f\!\left(\tfrac{z}{\beta}\right) + (1-\beta)\, f\!\left(\tfrac{1-z}{1-\beta}\right) \le \rho\right\}$
\State Compute inflated level: $\beta^* \gets g_{f,\rho}^{-1}(1-\alpha) = \sup\{\beta\in[0,1] : g_{f,\rho}(\beta) \le 1-\alpha\}$ \Comment{closed form if $f=\chi^2$ or TV; else bisection on $\beta$}

\State
\State \textbf{Step 4: Construct robust weighted prediction intervals}
\State Predict on target: $\hat{y}_j \gets \mathcal{A}.predict(x_j)$ for all $x_j \in \mathcal{D}_Q$
\If{the likelihood ratio $w(x)$ is known}
    \For{each test point $x_j \in \mathcal{D}_Q$, $j = 1, \ldots, n_2$}
        \State $\hat{C}_{f,\rho}(x_j) \gets \Call{RobustInterval}{x_j,\, w,\, \beta^*}$
    \EndFor
\Else
    \State Randomly split $\mathcal{D}_Q$ into two equal folds $\mathcal{D}_Q^{(0)}$ and $\mathcal{D}_Q^{(1)}$
    \For{$k = 0, 1$}
        \State Label $\mathcal{D}_P^{\text{train}}$ as $T=0$ and $\mathcal{D}_Q^{(1-k)}$ as $T=1$; train classifier $\mathcal{W}^{(k)}.fit\big(\mathcal{D}_P^{\text{train}} \cup \mathcal{D}_Q^{(1-k)}\big)$
        \State Estimate class probabilities $(p_0^{(k)}(x),p_1^{(k)}(x)) \gets \mathcal{W}^{(k)}.predict\_proba(x)$
        \State Apply a floor of $10^{-10}$ to both probabilities, as in the implementation of \citet{ai2024not}.
        \State Form weight function $\hat{w}^{(k)}(x) \gets p_1^{(k)}(x)/p_0^{(k)}(x)$
        \For{each test point $x_j \in \mathcal{D}_Q^{(k)}$}
            \State $\hat{C}_{f,\rho}(x_j) \gets \Call{RobustInterval}{x_j,\, \hat{w}^{(k)},\, \beta^*}$
        \EndFor
    \EndFor
\EndIf
\State \Return $\{\hat{C}_{f,\rho}(x_j)\}_{j=1}^{n_2}$

\Statex
\Procedure{RobustInterval}{$x_j,\, w,\, \beta^*$}
    \State Compute total weight: $W_j \gets \sum_{i=1}^{n_{\text{cal}}} w(x_i) + w(x_j)$
    \State Compute probabilities: $\pi_i \gets \dfrac{w(x_i)}{W_j}$ for $i = 1, \ldots, n_{\text{cal}}$, and $\pi_{n_{\text{cal}}+1} \gets \dfrac{w(x_j)}{W_j}$
    \State Augment: $\tilde{S} \gets [S_1, \ldots, S_{n_{\text{cal}}}, \infty]$, $\;\tilde{\pi} \gets [\pi_1, \ldots, \pi_{n_{\text{cal}}}, \pi_{n_{\text{cal}}+1}]$
    \State Sort $\tilde{S}$ ascending (reordering $\tilde{\pi}$ accordingly); compute cumulative sums $C_k \gets \sum_{\ell=1}^{k} \tilde{\pi}_\ell$
    \State Find inflated quantile index: $k^* \gets \min\{k : C_k \geq \beta^*\}$
    \State \textbf{return} $[\,\hat{y}_j - \tilde{S}_{k^*},\; \hat{y}_j + \tilde{S}_{k^*}\,]$ \Comment{weighted quantile of scores at inflated level $\beta^*$}
\EndProcedure
\end{algorithmic}
\end{algorithm}

\begin{algorithm}[H]
\caption{Entropy Balancing (EB)}
\label{alg:entropy_balanced_conformal}
\begin{algorithmic}[1]
\State \textbf{Input:}
\State \quad Labeled source data $\mathcal{D}_P$ ($n_1$ data points)
\State \quad Unlabeled target data $\mathcal{D}_Q$ ($n_2$ data points)
\State \quad Split proportion $\kappa$ for training/calibration split
\State \quad Target coverage level $1-\alpha$
\State \quad Learning algorithm for base model $\mathcal{A}$
\State \quad Feature maps $f=(f_1,\ldots,f_K)^\top$ to balance (e.g., $x$, $x\odot x$, or both)
\State \quad \textit{(Optional)} balance tolerance $\delta_{\mathrm{EB}} \geq 0$
\State \textbf{Output:} Prediction sets $\hat{C}_\alpha(x)$ for the $n_2$ unlabeled points

\State
\State \textbf{Step 1: Split labeled data, train base model, and compute nonconformity scores}
\State Randomly split $\mathcal{D}_P$ into training set $\mathcal{D}_P^{\text{train}}$ (proportion $\kappa$) and calibration set $\mathcal{D}_P^{\text{cal}}$ (proportion $1-\kappa$), with $|\mathcal{D}_P^{\text{cal}}| = n_{\text{cal}}$
\State Train base model: $\mathcal{A}.fit(\mathcal{D}_P^{\text{train}})$
\State Predict on calibration set: $\hat{y}_i \gets \mathcal{A}.predict(x_i)$ for all $x_i \in \mathcal{D}_P^{\text{cal}}$
\State Compute scores: $S_i \gets |y_i - \hat{y}_i|$ for $i = 1, \ldots, n_{\text{cal}}$

\State
\State \textbf{Step 2: Balance the calibration set to the target set}
\State Compute target moments: $\bar{f}_Q \gets n_2^{-1}\sum_{j=1}^{n_2} f(x_j)$ for $x_j \in \mathcal{D}_Q$
\State Solve for calibration weights:
\Statex
\[
\hat{p} \gets \operatorname*{argmax}_{p \in \mathbb{R}^{n_{\text{cal}}}}
    -\sum_{i=1}^{n_{\text{cal}}} p_i \log p_i
\]
\Statex
\[
\text{subject to} \quad
\sum_{i=1}^{n_{\text{cal}}} p_i = 1,\quad
p_i \geq 0,\quad
\Bigl\| \sum_{i=1}^{n_{\text{cal}}} p_i f(x_i) - \bar{f}_Q \Bigr\|_\infty \leq \delta_{\mathrm{EB}}
\]
\Statex \Comment{$\delta_{\mathrm{EB}}=0$ gives exact moment balance; $\delta_{\mathrm{EB}}>0$ relaxes each moment constraint coordinatewise.}

\State
\State \textbf{Step 3: Compute the entropy-balanced quantile}
\State Sort scores ascending, $S_{(1)} \leq \cdots \leq S_{(n_{\text{cal}})}$, and reorder the weights accordingly as $\hat{p}_{(1)}, \ldots, \hat{p}_{(n_{\text{cal}})}$
\State Compute cumulative weights: $C_k \gets \sum_{\ell=1}^{k} \hat{p}_{(\ell)}$ for $k = 1, \ldots, n_{\text{cal}}$
\State Find quantile index: $k^* \gets \min\{k : C_k \geq 1-\alpha\}$
\State Set threshold: $\hat{q}_{\mathrm{EB}} \gets S_{(k^*)}$
\Statex \Comment{Equivalently, $\hat{q}_{\mathrm{EB}} = \inf\{t : \sum_{i=1}^{n_{\text{cal}}} \hat{p}_i \mathbbm{1}\{S_i \leq t\} \geq 1-\alpha\}$.}

\State
\State \textbf{Step 4: Construct prediction intervals for test points}
\State Predict on target: $\hat{y}_j \gets \mathcal{A}.predict(x_j)$ for all $x_j \in \mathcal{D}_Q$
\For{each test point $x_j \in \mathcal{D}_Q$, $j = 1, \ldots, n_2$}
    \State Construct interval: $\hat{C}_\alpha(x_j) \gets [\hat{y}_j - \hat{q}_{\mathrm{EB}},\; \hat{y}_j + \hat{q}_{\mathrm{EB}}]$
\EndFor
\State \Return $\{\hat{C}_\alpha(x_j)\}_{j=1}^{n_2}$
\end{algorithmic}
\end{algorithm}

\section{Experiment details and results for low-dimensional scenarios}

\subsection{Method configurations}
\label{sec:lowdim-method-configurations}

\paragraph{Density-ratio estimation.}
Four evaluated methods (WCP, iso-DRL, WRCP, and DRP) require estimating the covariate density ratio between the source and target distributions. In each case, a probabilistic classifier is trained on pooled covariates with source observations labeled zero and target observations labeled one. WCP uses standard $\ell_2$-penalized logistic regression
with predicted probabilities clipped to $[0.01,0.99]$, its implementation
default. iso-DRL also uses standard $\ell_2$-penalized logistic regression and
its implementation-default clipping threshold of $10^{-6}$; the estimated log
density ratio defines the one-dimensional ordering for the isotonic risk
projection. WRCP instead uses cross-validated $\ell_1$-penalized logistic
regression, retains its implementation-default probability floor of
$10^{-10}$, and converts the fitted odds to target-to-source density-ratio
weights. DRP uses a Super Learner domain classifier, with predicted
target-domain probabilities clipped to $[0.1,0.9]$ before conversion to
domain odds, following the authors' implementation. These stabilization
parameters are not tuned.

\paragraph{Entropy balancing in Setting~4.}
We choose calibration weights so that the first and second moments of each
of the five covariates match those in the target sample. To improve numerical
stability during optimization, we rescale each covariate in both samples
using $Z_k=(X_k-10.5)/9.5$, where $10.5$ and $9.5$ are the midpoint and
half-range of the known source support $[1,20]$, respectively. This
transformation maps $[1,20]$ to $[-1,1]$ and puts $Z_k$ and $Z_k^2$ on
comparable scales. Because the weights sum to one, matching the means of
$Z_k$ and $Z_k^2$ is equivalent to matching the means of $X_k$ and $X_k^2$.
We enforce exact moment balance with a numerical tolerance of \(10^{-6}\).

\paragraph{CPCG.}
We use the agnostic RKHS version of CPCG to control coverage errors over
a broad class of smooth covariate-dependent deviations. This allows the
calibration threshold to adjust locally across covariate space without
requiring predefined subgroups or known density-ratio functions.
We use a radial basis function (RBF) kernel
with \(\gamma_{\mathrm{RBF}}=12.5\) and RKHS regularization parameter \(\lambda=0.005\).
Here, \(\gamma_{\mathrm{RBF}}\) controls the locality of the kernel-based adjustment, with
larger values allowing more localized variation across covariate space, while
\(\lambda\) controls the amount of regularization, with smaller values allowing
the threshold function to deviate more from a constant. This choice is
appropriate for our benchmark because the low-dimensional simulations involve
continuous covariates and shifts whose affected regions may not be known a
priori, although the added flexibility comes with greater computational cost.

\paragraph{$f$-divergence specifications.}
The distributionally robust procedures (DRO-CP, iso-DRL, and WRCP) each require specifying an $f$-divergence to define their uncertainty sets. We use the $\chi^2$-divergence for DRO-CP and the KL divergence for iso-DRL and WRCP, matching the primary experimental configurations in the original studies for each method.
Appendix~\ref{sec:lowdim-radii} describes how we choose the robustness radii.

\subsection{Choice of robustness radii}
\label{sec:lowdim-radii}

DRO-CP provides two data-adaptive procedures for selecting the robustness
radius from calibration data, whereas iso-DRL and WRCP require a
user-specified radius. To facilitate comparison across the three methods,
we evaluate all three over a common grid of prespecified radii. We also
report results obtained using the two data-adaptive procedures originally
proposed for DRO-CP.

\paragraph{Data-adaptive radius selection for DRO-CP.}
Both procedures use worst-direction validation \citep{cauchois2024robust}.
In each replication, we split the calibration sample in half and use the
first half to estimate a direction associated with large nonconformity
scores. The OLS procedure regresses the scores on the covariates. The SVM
procedure fits a linear classifier to distinguish observations in the top
20\% of scores ($\delta=0.2$) from the rest. On the second half, each
procedure finds the score threshold needed to attain the target coverage
over every slab along the estimated direction containing at least a
$\delta$ fraction of the observations. It then inverts the $\chi^2$ robust
quantile map to estimate $\widehat\rho$.

\paragraph{Fixed-grid comparison.}
For DRO-CP, iso-DRL, and WRCP, we use the common radius grid
\(\rho\in\{0.005,0.01,0.015,0.02,0.025,0.05\}\).
For each method and setting, we report the grid point whose empirical
target coverage across 500 replications is closest to the nominal level
of 0.90. This post-hoc criterion serves only to summarize the fixed-grid
results in Table~\ref{tab:low-dimensional-results}.
Table~\ref{tab:low-dimensional-selected-radii} lists the selected radii
and corresponding coverage levels.

\begin{table}[htbp]
\centering
\small
\renewcommand{\arraystretch}{1.1}
\begin{tabular}{lccc}
\toprule
\textbf{Setting} & \textbf{DRO-CP} & \textbf{iso-DRL} & \textbf{WRCP} \\
\midrule
1: Linear-Hom    & 0.005 (0.926) & 0.005 (0.903) & 0.005 (0.928) \\
2: Nonlinear-Hom & 0.025 (0.885) & 0.050 (0.860) & 0.005 (0.930) \\
3: Nonlinear-Het & 0.050 (0.896) & 0.050 (0.850) & 0.005 (0.928) \\
4: Uniform-Het   & 0.020 (0.898) & 0.050 (0.855) & 0.005 (0.937) \\
\bottomrule
\end{tabular}
\caption{Selected radii for the fixed-grid robust methods in the
low-dimensional simulations. Each entry reports the selected radius \(\rho\);
the corresponding empirical coverage is shown in parentheses.}
\label{tab:low-dimensional-selected-radii}
\end{table}

\subsection{Supplementary simulation results}

\subsubsection{Data-adaptive DRO-CP results}
Table~\ref{tab:lowdim-adaptive-drocp} reports the results for the SVM-based
procedure. The corresponding OLS results appear in the DRO-CP-OLS column
of Table~\ref{tab:low-dimensional-results}.

\begin{table}[htbp]
\centering
\small
\renewcommand{\arraystretch}{1.1}
\begin{tabular}{lrrr}
\toprule
\textbf{Setting} & \textbf{Coverage} & \textbf{Finite width} &
\textbf{Infinite intervals (\%)} \\
\midrule
1: Linear-Hom    & 0.938 & 3.75 & 0.00 \\
2: Nonlinear-Hom & 0.906 & 15.12 & 0.00 \\
3: Nonlinear-Het & 0.869 & 26.59 & 0.00 \\
4: Uniform-Het   & 0.945 & 60.33 & 0.00 \\
\bottomrule
\end{tabular}
\caption{Low-dimensional results for the SVM-based data-adaptive DRO-CP radius
estimator. All results use $\chi^2$ divergence and are averaged over 500 Monte
Carlo replications. Finite width is averaged over finite target intervals
only.}
\label{tab:lowdim-adaptive-drocp}
\end{table}

\subsubsection{Ridge coefficient estimates in Setting~1}
Across 500 replications, the ridge estimates are concentrated around the true coefficient values, indicating that the fitted model closely recovers the correctly specified conditional mean. This supports the approximate exchangeability of the residual-based nonconformity scores despite covariate shift between the source and target populations.
\begin{figure}[htbp]
    \centering
    \includegraphics[width=0.9\textwidth]{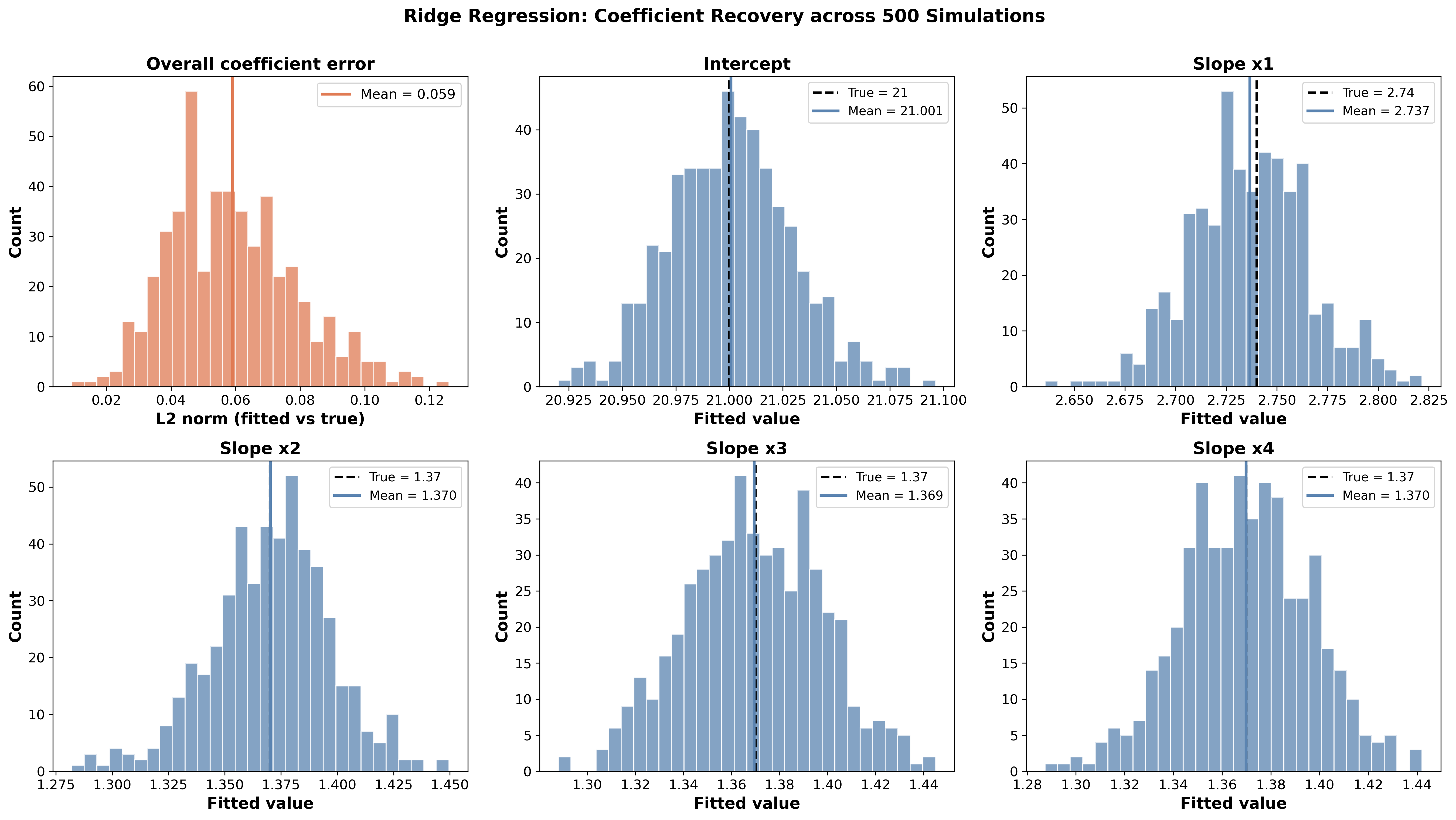}
    \caption{Distribution of estimated coefficients in low-dimensional Setting~1. }
    \label{fig:correct_conditional_model}
\end{figure}

\subsubsection{Correlated-covariate extension}
\label{sec:lowdim-correlated-covariates}
To assess whether the conclusions from Setting~3 are sensitive to correlation
among the covariates, we considered an additional design in which
$X\sim\mathcal{N}(0,\Sigma)$, with $\Sigma_{jj}=1$ and
$\Sigma_{jk}=0.2$ for $j\neq k$.  The conditional outcome distribution is
otherwise unchanged from Setting~3:
\begin{equation*}
Y=21+2.74\exp(X_1)+1.37X_2+1.37X_3^2+1.37X_4
  +(1+3X_1^2)\varepsilon,
\qquad \varepsilon\sim\mathcal{N}(0,1).
\end{equation*}
In each of 500 replications, we draw a finite pool of 5,000
covariate vectors, select 3,000 observations as the unweighted source sample,
and use the remaining 2,000 observations as a target pool.  We then resample
2,000 target observations with weights proportional to
$\exp(X^\top\gamma)$, where
$\gamma=(-1,0.5,-0.25,-0.1)^\top$.  The source sample is divided equally into
1,500 training and 1,500 calibration observations.  As in Settings~1--3, the
working outcome model is ridge regression with penalty one fitted to the four
untransformed covariates, and the nominal coverage level is 0.90.

Table~\ref{tab:lowdim-correlated-covariates} reports the resulting
coverage and mean finite interval width. To match
Table~\ref{tab:low-dimensional-results}, the fixed-radius columns use the
radius with coverage closest to 0.90 over the common grid
$\{0.005,0.01,0.015,0.02,0.025,0.05\}$: this selects $\rho=0.05$ for DRO-CP
and iso-DRL and $\rho=0.005$ for WRCP. EB balances the first and raw second
moments exactly and uses a single weighted calibration-score quantile at
level $1-\alpha$ for all target observations. CPCG uses the dedicated
agnostic RKHS configuration with RBF kernel parameter $\gamma_{\mathrm{RBF}}=12.5$ and
regularization $\lambda=0.005$.

\begin{table}[htbp]
\centering
\scriptsize
\renewcommand{\arraystretch}{1.05}
\resizebox{\textwidth}{!}{%
\begin{tabular}{l r @{\hspace{18pt}} rr @{\hspace{18pt}} c @{\hspace{18pt}} r @{\hspace{18pt}} rrrr}
\toprule
 & \multicolumn{1}{c}{\emph{Baseline}}
 & \multicolumn{2}{c}{\emph{Weight-based}}
 & \multicolumn{1}{c}{\emph{Estimating-equation}}
 & \multicolumn{1}{c}{\emph{Conditional}}
 & \multicolumn{4}{c}{\emph{Distributionally robust}} \\
\cmidrule(lr){2-2}\cmidrule(lr){3-4}\cmidrule(lr){5-5}\cmidrule(lr){6-6}\cmidrule(lr){7-10}
 & \textbf{SCP} & \textbf{WCP} & \textbf{EB} & \multicolumn{1}{c}{\textbf{DRP}} & \textbf{CPCG} & \textbf{DRO-CP-OLS} & \textbf{DRO-CP} & \textbf{iso-DRL} & \textbf{WRCP} \\
\midrule
Coverage                  & 0.795 & 0.903 & 0.899 & 0.853 & 0.815 & 0.883 & 0.897 & 0.855 & 0.929 \\
Average finite width      & 17.78 & 31.94 & 31.51 & 25.95 & 19.46 & 28.78 & 30.56 & 24.07 & 38.46 \\
Infinite intervals (\%)   & 0.00 & 0.00 & 0.00 & 0.00 & 0.00 & 0.00 & 0.00 & 0.00 & 0.00 \\
\bottomrule
\end{tabular}%
}
\caption{Results for the correlated-covariate analogue of Setting~3.
Columns are blocked by method class as in
Table~\ref{tab:low-dimensional-results}.  Width is averaged over finite target
intervals.}
\label{tab:lowdim-correlated-covariates}
\end{table}

The qualitative pattern is nearly unchanged from the independent-covariate
Setting~3.  SCP substantially under-covers because the working ridge model is
misspecified and the heteroskedastic residual distribution changes under the
target tilt.  WCP and EB restore coverage to approximately the nominal level,
with similar finite widths, while fixed-radius DRO-CP is also close to nominal.
CPCG improves coverage over SCP but remains below nominal, as do DRP,
iso-DRL, and the OLS-based adaptive DRO-CP.  WRCP is conservative and
produces the widest intervals.
Thus, moderate equicorrelation among the four covariates does not
materially change the main coverage--efficiency conclusions from Setting~3.

\section{Experiment details and results for high-dimensional scenarios}

\subsection{High-dimensional entropy-balancing tolerance grids}
\label{sec:highdim-eb-tolerance-grids}
For the relaxed EB in Equation~\eqref{eq:highdim-eb-tolerance}, we choose
the tolerance separately in each replication as the smallest value on the
corresponding prespecified grid that yields a valid entropy-balancing solution.
The choice depends only on the calibration and target covariates. The grids
used in each setting are
\begin{align*}
\mathcal{G}_{\mathrm{HD1}}
={}&\{0.30,0.35,0.40,0.45,0.50,0.55,0.60,0.65,0.70,0.75,\\
&\phantom{\{}0.80,0.85,0.90,0.95,1.00,1.20,1.50,2.00,2.50,3.00,3.30\},\\
\mathcal{G}_{\mathrm{HD2}}
={}&\{0.55,0.80,0.95,1.20,1.50,2.00,2.50,3.50,5.00,7.50\},\\
\mathcal{G}_{\mathrm{HD3}}
={}&\{0.55,0.80,0.95,1.20,1.50,2.00,2.50,3.50,5.00,7.50\}.
\end{align*}
Across the 500 replications, the selected tolerance ranged from 0.30 to 3.30
in HD1 (median 0.45) and from 0.55 to 7.50 in both HD2 and HD3 (median 0.80).
Every replication yielded a valid solution at one of the grid values.

\subsection{Selected high-dimensional robust radii}
We use the same radius grid and post hoc selection criterion as in the
low-dimensional simulations (Appendix~\ref{sec:lowdim-radii}).
Table~\ref{tab:highdim-selected-radii} lists the radii selected for each
method and setting in Table~\ref{tab:highdim-results}.

\begin{table}[htbp]
\centering
\small
\renewcommand{\arraystretch}{1.1}
\begin{tabular}{lccc}
\toprule
\textbf{Setting} & \textbf{DRO-CP} & \textbf{iso-DRL} & \textbf{WRCP} \\
\midrule
HD1 & 0.005 (0.924) & 0.005 (0.901) & 0.005 (1.000) \\
HD2 & 0.005 (0.898) & 0.050 (0.885) & 0.005 (1.000) \\
HD3 & 0.050 (0.602) & 0.050 (0.532) & 0.005 (1.000) \\
\bottomrule
\end{tabular}
\caption{Selected radii for the fixed-grid robust methods in the
high-dimensional simulations. Each entry gives the selected radius $\rho$;
the corresponding empirical coverage appears in parentheses.}
\label{tab:highdim-selected-radii}
\end{table}

\subsection{Complete high-dimensional results}
Table~\ref{tab:highdim-full-results} reports coverage, average finite width,
and the percentage of infinite intervals for every robust-method
configuration. Every configuration contains 500 replications.

\begin{table}[htbp]
\centering
\scriptsize
\renewcommand{\arraystretch}{1.05}
\resizebox{\textwidth}{!}{%
\begin{tabular}{lccc}
\toprule
\textbf{Method / radius} & \textbf{HD1} & \textbf{HD2} & \textbf{HD3} \\
\midrule
DRO-CP, $\rho=0.005$ & 0.9244 / 5.6639 / 0.0000 & 0.8984 / 6.8640 / 0.0000 & 0.5363 / 9.2823 / 0.0000 \\
DRO-CP, $\rho=0.010$ & 0.9338 / 5.8710 / 0.0000 & 0.9091 / 7.1202 / 0.0000 & 0.5516 / 9.6996 / 0.0000 \\
DRO-CP, $\rho=0.015$ & 0.9389 / 5.9847 / 0.0000 & 0.9165 / 7.2557 / 0.0000 & 0.5622 / 9.9412 / 0.0000 \\
DRO-CP, $\rho=0.020$ & 0.9444 / 6.0988 / 0.0000 & 0.9227 / 7.4149 / 0.0000 & 0.5699 / 10.1923 / 0.0000 \\
DRO-CP, $\rho=0.025$ & 0.9444 / 6.0988 / 0.0000 & 0.9227 / 7.4149 / 0.0000 & 0.5699 / 10.1923 / 0.0000 \\
DRO-CP, $\rho=0.050$ & 0.9590 / 6.5375 / 0.0000 & 0.9390 / 7.9705 / 0.0000 & 0.6022 / 11.2174 / 0.0000 \\
DRO-CP (OLS) & 0.9567 / 6.6438 / 0.0000 & 0.9395 / 8.0952 / 0.0000 & 0.6113 / 11.6240 / 0.0000 \\
DRO-CP (SVM) & 0.9586 / 6.6728 / 0.0000 & 0.9393 / 8.0632 / 0.0000 & 0.6138 / 11.7341 / 0.0000 \\
\midrule
iso-DRL, $\rho=0.005$ & 0.9014 / 5.2876 / 0.0000 & 0.8719 / 6.3919 / 0.0000 & 0.5091 / 8.6134 / 0.0000 \\
iso-DRL, $\rho=0.010$ & 0.9035 / 5.3203 / 0.0000 & 0.8744 / 6.4360 / 0.0000 & 0.5130 / 8.7170 / 0.0000 \\
iso-DRL, $\rho=0.015$ & 0.9049 / 5.3483 / 0.0000 & 0.8754 / 6.4696 / 0.0000 & 0.5155 / 8.7894 / 0.0000 \\
iso-DRL, $\rho=0.020$ & 0.9066 / 5.3795 / 0.0000 & 0.8772 / 6.4985 / 0.0000 & 0.5176 / 8.8351 / 0.0000 \\
iso-DRL, $\rho=0.025$ & 0.9086 / 5.3992 / 0.0000 & 0.8786 / 6.5266 / 0.0000 & 0.5196 / 8.8887 / 0.0000 \\
iso-DRL, $\rho=0.050$ & 0.9149 / 5.5227 / 0.0000 & 0.8852 / 6.6580 / 0.0000 & 0.5320 / 9.2102 / 0.0000 \\
\midrule
WRCP, $\rho=0.005$ & 0.9998 / 7.7623 / 98.8670 & 0.9999 / 9.6255 / 99.2840 & 1.0000 / 20.3875 / 99.2840 \\
WRCP, $\rho=0.010$ & 0.9999 / 7.9937 / 99.3100 & 1.0000 / 9.8350 / 99.6110 & 1.0000 / 20.4037 / 99.6110 \\
WRCP, $\rho=0.015$ & 0.9999 / 8.1175 / 99.5060 & 1.0000 / 9.8696 / 99.7570 & 1.0000 / 21.8351 / 99.7570 \\
WRCP, $\rho=0.020$ & 1.0000 / 8.3141 / 99.6640 & 1.0000 / 10.2064 / 99.8450 & 1.0000 / 24.1657 / 99.8450 \\
WRCP, $\rho=0.025$ & 1.0000 / 8.4704 / 99.7730 & 1.0000 / 10.2236 / 99.9010 & 1.0000 / 24.0183 / 99.9010 \\
WRCP, $\rho=0.050$ & 1.0000 / 8.5557 / 99.9620 & 1.0000 / 11.4490 / 99.9840 & 1.0000 / 26.7538 / 99.9840 \\
\bottomrule
\end{tabular}%
}
\caption{Complete high-dimensional results for the fixed-radius grids and
adaptive DRO-CP choices. Each entry reports empirical coverage / average
finite interval width / infinite intervals (\%). Width is averaged over finite
target intervals only. Results for SCP, WCP, DRP, CPCG, and EB are reported in
Table~\ref{tab:highdim-results}.}
\label{tab:highdim-full-results}
\end{table}

\clearpage

\section{Experiment details and results for Communities and Crime}
\label{sec:communities-crime-details}

\subsection{Data preprocessing}
The outcome is \texttt{ViolentCrimesPerPop}. Excluding \texttt{state},
\texttt{county}, \texttt{community}, \texttt{communityname}, and \texttt{fold}
leaves 122 numeric predictors. We compute medians across all 1,994 communities
for imputation and domain construction (Table~\ref{tab:crime-domain-sizes}).
The domains remain fixed across replications. Only the source training and
calibration split varies.

\begin{table}[htbp]
\centering
\small
\renewcommand{\arraystretch}{1.1}
\begin{tabular}{lrrrrr}
\toprule
\textbf{Split variable} & \textbf{Median} & \textbf{Source} &
\textbf{Training} & \textbf{Calibration} & \textbf{Target} \\
\midrule
Black    & 0.06 & 1,024 & 512 & 512 & 970 \\
White    & 0.85 & 1,032 & 516 & 516 & 962 \\
Hispanic & 0.04 & 1,041 & 520 & 521 & 953 \\
Asian    & 0.07 & 998   & 499 & 499 & 996 \\
\bottomrule
\end{tabular}
\caption{Medians of the processed covariates and sample sizes for each source--target partition.}
\label{tab:crime-domain-sizes}
\end{table}

We adapt the median split of \citet{joshi2025conformal}, who train on a
pooled random sample before forming the domains and separate the unlabeled
target sample from the evaluation set. We form the domains first and train
only on source communities. All target covariates are available for adaptation.
We use all target outcomes for evaluation and retrospective radius selection.

\subsection{Method configurations and choice of robustness radii}
As in Appendix~\ref{sec:lowdim-method-configurations}, WCP uses logistic
regression, DRP uses its default Super Learner density-ratio estimator, and
CPCG uses the agnostic RKHS configuration. DRO-CP uses $\chi^2$ divergence,
while iso-DRL and WRCP use KL divergence.

We follow the radius selection procedures in Appendix~\ref{sec:lowdim-radii},
adding $\rho=0.1$ to the grid for DRO-CP, iso-DRL, and WRCP.
In Black, White, Hispanic, and Asian order,
the selected DRO-CP radii are $(0.1,0.005,0.01,0.005)$,
the iso-DRL radii are $(0.1,0.015,0.1,0.005)$, and WRCP uses $0.005$
for all four partitions. OLS- and SVM-based DRO-CP estimate their radii
from calibration data.

\subsection{Entropy balancing}
Exact balance is infeasible because every source value of the splitting
variable $Z$ is at most the median, while every target value exceeds it.
For any nonnegative calibration weights $p_i$ that sum to one, we have
\[
\sum_{i=1}^{n_{\mathrm{cal}}} p_i Z_i
\leq \operatorname{median}(Z)
< \frac{1}{n_2}
  \sum_{j=1}^{n_2} Z_j^{\mathrm{target}}.
\]
We therefore relax the constraints on the first and raw second moments of
all 122 predictors using a tolerance $\delta_{\mathrm{EB}}\in\{0.16,0.18,\ldots,0.34\}$.
For each partition, we choose the smallest tolerance that yields feasible
weights in all 1,000 replications. This choice depends
only on covariates and solver feasibility. In the order of
Table~\ref{tab:crime-domain-sizes}, the tolerances are $(0.30,0.16,0.26,0.22)$.
The mean effective sample sizes $(\sum_i \hat p_i^2)^{-1}$ are 149.1, 19.8,
331.7, and 324.5 out of 512, 516, 521, and 499 calibration observations,
respectively. The White split has the most concentrated weights despite
near-nominal coverage.

\subsection{SVM-based DRO-CP results}
Table~\ref{tab:crime-svm-results} complements the OLS-based and fixed-grid
DRO-CP results in Table~\ref{tab:communities-crime-results}.

\begin{table}[htbp]
\centering
\small
\renewcommand{\arraystretch}{1.1}
\begin{tabular}{lrrr}
\toprule
\textbf{Split variable} & \textbf{Coverage} & \textbf{Finite width} &
\textbf{Infinite intervals (\%)} \\
\midrule
Black & 0.785 & 0.449 & 0.00 \\
White & 0.991 & 0.761 & 0.00 \\
Hispanic & 0.958 & 0.783 & 0.00 \\
Asian & 0.981 & 0.761 & 0.00 \\
\bottomrule
\end{tabular}
\caption{SVM-based adaptive DRO-CP results over the same 1,000 source
train/calibration splits.}
\label{tab:crime-svm-results}
\end{table}

\end{document}